\documentclass[11pt]{article}

\usepackage[preprint]{acl}

\usepackage{times}
\usepackage{latexsym}

\usepackage[T1]{fontenc}

\usepackage[utf8]{inputenc}

\usepackage[expansion=false]{microtype}

\IfFileExists{inconsolata.sty}{\usepackage{inconsolata}}{}

\usepackage{graphicx}

\usepackage{amsmath,amssymb,amsthm}
\usepackage{booktabs}
\usepackage{algorithm}
\usepackage{algpseudocode}
\usepackage{enumitem}
\usepackage{tikz}
\usepackage{pgfplots}
\pgfplotsset{compat=1.16}

\newcommand{\method}{PolyClone}
\newcommand{\acq}{CoverBargain}
\newcommand{\gpt}{\mbox{GPT-4o-mini}}
\newcommand{\gptnew}{\mbox{GPT-5.4-mini}}
\newcommand{\gptoss}{\mbox{gpt-oss-120b}}
\newcommand{\qwen}{\mbox{Qwen-2.5}}

\newcommand{\qwens}{\mbox{Qwen-2.5-1.5B}}
\newcommand{\qwenm}{\mbox{Qwen-2.5-3B}}
\newcommand{\llamam}{\mbox{Llama-3.2-3B}}
\newcommand{\llamal}{\mbox{Llama-3-8B}}
\newcommand{\pool}{\mathcal{U}}
\newcommand{\probes}{\mathcal{P}}
\newcommand{\rich}{\mathcal{R}}
\newcommand{\cls}{\mathcal{C}}
\newtheorem{proposition}{Proposition}

\title{\method{}: Probe-Anchored Multi-Domain Model Extraction}

\author{Jeonghyun Lee \\
  National Security Research Institute \\
  Republic of Korea \\
  \texttt{jeonghyun@nsr.re.kr} \\\And
  Seungjin Ryu$^{\dagger}$ \\
  National Security Research Institute \\
  Republic of Korea \\
  \texttt{sjryu@nsr.re.kr} \\}

\begin{document}
\maketitle
\makeatletter
\ifacl@anonymize\else
\begingroup\renewcommand{\thefootnote}{$\dagger$}\footnotetext{Corresponding author.}\endgroup
\fi
\makeatother

\begin{abstract}
A single large language model (LLM) translates, summarizes, writes code, and answers expert questions, and this breadth is its value. Yet model extraction research still targets one domain or one query distribution at a time, which understates the threat. We present PolyClone, to our knowledge the first LLM extraction method that covers many domains under one query budget, given only a few example inputs per domain. One budget is hard to share: domains that each buy only for themselves miss queries that serve several of them, whereas maximizing total usefulness spends the budget where needs overlap and neglects the rest. PolyClone instead lets the domains bargain over one purchase from a public pool: they split the cost of shared queries, so the budget goes further than if each bought alone, and no domain is neglected. It then trains one student on the responses, guarding against the skewed label frequencies of the few examples. With 14 target domains, it exceeds all baselines for every pair of three teachers and three students and raises the mean agreement with the teacher from 0.529 to 0.640, a gain 1.5$\times$ that of plain fine-tuning and over 4$\times$ that of the best recent method.
\end{abstract}

\section{Introduction}
\label{sec:intro}

Large language models (LLMs) have advanced rapidly. One model now translates between languages, summarizes documents, writes and explains code, and answers questions that require expert knowledge \citep{brown2020language,openai2023gpt4}. Because such models are expensive to train, the most capable ones are served behind text-in, text-out APIs. The same interface, however, can be abused to replicate the model. Without access to the model's parameters or training data, an adversary queries the model (the \emph{teacher}), collects its responses, and trains a copy (the \emph{student}) on them, an attack known as \emph{model extraction} \citep{tramer2016stealing,oliynyk2023know}.

\begin{figure}[t]
\centering
\includegraphics[width=\columnwidth]{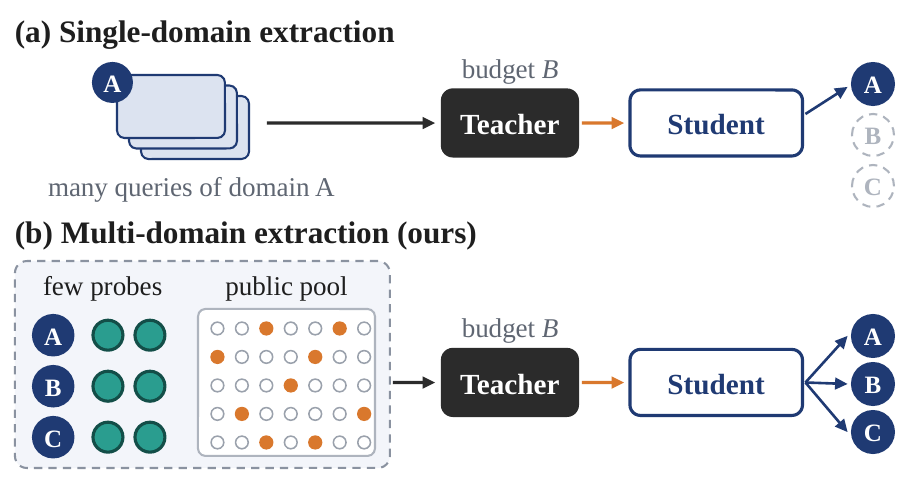}
\caption{Single-domain and multi-domain model extraction. (a)~Existing methods target one domain. (b)~In our setting, the adversary has a few example inputs per target domain (the probes), buys most of its queries (orange) from a generic public pool under a single budget, and trains one student for all domains.}
\label{fig:goal}
\end{figure}

Model extraction was first studied for classifiers, most actively for image classification \citep{papernot2017practical,orekondy2019knockoff,jagielski2020high}, and it is effective against language models as well: open chat models have been trained on the responses of proprietary LLMs \citep{taori2023alpaca,chiang2023vicuna}, and recent methods such as LoRD, GAD, and GRGC improve how a student learns from a teacher's responses \citep{liang-etal-2025-yes,ye2025gad,cui2026grgc}.

LLMs, however, differ from classifiers in what makes them worth extracting. A classifier performs a single task, whereas the intelligence of an LLM is multifaceted. The goal of extracting an LLM is therefore to imitate this composite ability, not the knowledge of one domain.

Existing methods do not pursue this goal: they target a single domain or a single query distribution. Applying such a method to each domain in turn does not achieve it either: each domain then buys queries for itself only, although a query can serve several domains. Moreover, if every domain gets its own student, none of the students has the composite ability. Studying one domain at a time thus understates the threat.

We therefore study \emph{multi-domain} extraction (Figure~\ref{fig:goal}): one student must serve several target domains under a single query budget. Realistic \mbox{inputs} are hard to collect for every domain, so we assume that the adversary has only a few example inputs per domain, the \emph{probes}, and draws all other queries from a generic public pool.

Multi-domain extraction under this threat model raises three difficulties. First, the needs of the domains \emph{overlap} unevenly. A query near several domains is useful to all of them, so a selection that maximizes total usefulness concentrates the budget where needs overlap and neglects a domain whose needs no other domain shares. Second, these needs have \emph{no common scale}. Before a response is bought, the usefulness of a query can only be estimated from text, and comparing such estimates directly across domains lets their arbitrary scales dominate how the budget is divided. Third, the \emph{few probes} are the only in-domain examples, and a student trained on them overfits to them and favors their labels.

\begin{figure*}[t]
\centering
\includegraphics[width=\textwidth]{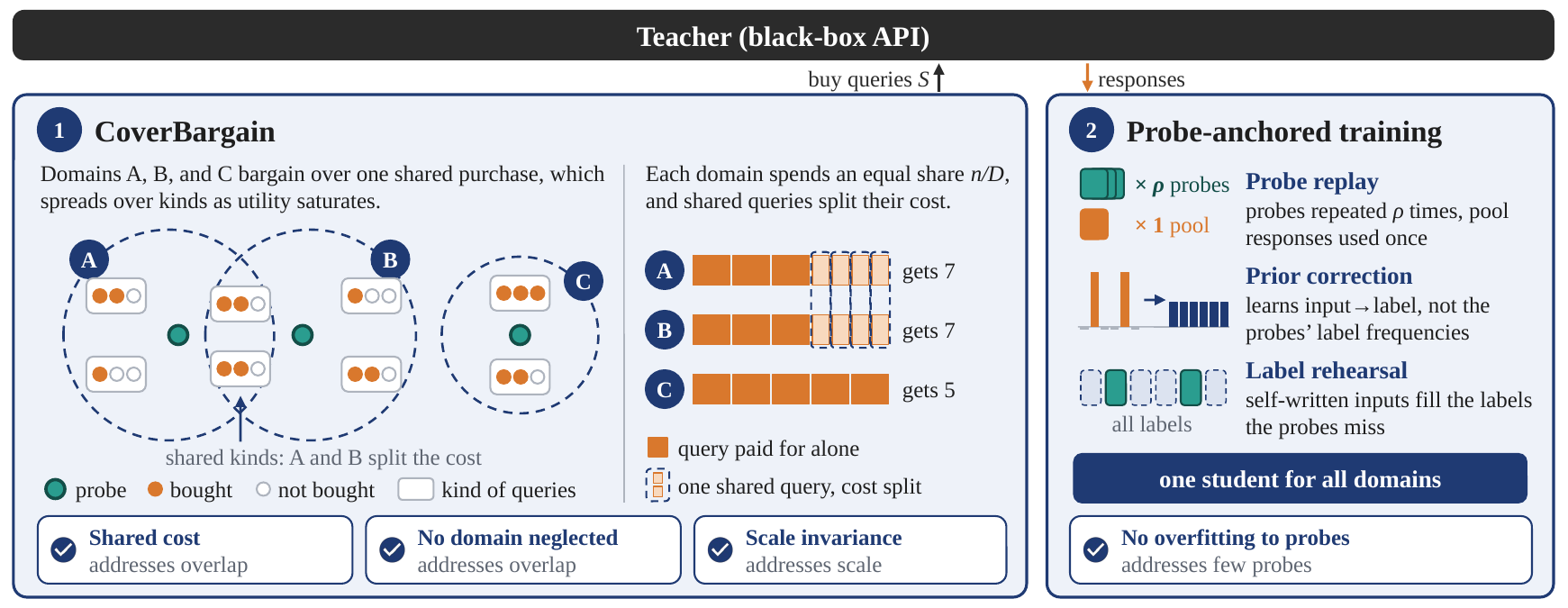}
\caption{Overview of \method{}. (1)~\acq{} lets all domains bargain over one purchase from the pool; a dashed circle holds the pool queries near the probes of one domain. At the optimum of the relaxation, every domain spends an equal share of the budget, the domains split the cost of the queries they share (A and B), and a domain whose needs no other domain shares (C) still spends its full share (Section~\ref{sec:properties}). (2)~Probe-anchored training trains one student on the purchased responses and the replayed probes, with a prior correction and label rehearsal (Section~\ref{sec:training}).}
\label{fig:method}
\end{figure*}

To overcome these difficulties, we propose \method{}, to our knowledge the first method for multi-domain LLM extraction (Figure~\ref{fig:method}). Our contributions are:
\begin{itemize}[nosep,leftmargin=*]
\item We formulate multi-domain LLM extraction, with one student, one query budget, a few probes per domain, and a generic public pool.
\item We propose \acq{}, which addresses overlap and scale by letting all domains bargain over one purchase under the Nash bargaining objective: they split the cost of the queries they share, and the result does not depend on the scale of any domain. We prove that, under a continuous relaxation of the purchase, each domain gets at least what its equal share of the budget would buy alone.
\item We propose probe-anchored training, which addresses the few probes by replaying them, correcting their skewed label prior, and rehearsing the labels they miss on self-written inputs.
\item With 2{,}800 teacher responses and 14 target domains, \method{} exceeds all baselines for every pair of three teachers and three students. On average, it raises agreement from 0.529 to 0.640, a gain 1.5$\times$ that of plain fine-tuning (SeqKD) and more than 4$\times$ that of LoRD, GAD, and GRGC\@.
\end{itemize}

\section{Related Work}

\paragraph{Model extraction.}
\citet{tramer2016stealing} introduced model extraction by recovering simple models from the confidence scores of prediction APIs. Deep image classifiers were then copied from their outputs on synthetic queries \citep{papernot2017practical}, on unrelated natural images \citep{orekondy2019knockoff}, and on generated queries \citep{truong2021data,kariyappa2021maze}. Language models proved equally vulnerable: BERT-based APIs, translation systems, and text classifiers were imitated from their outputs \citep{krishna2020thieves,wallace-etal-2020-imitation,he-etal-2021-model,xu-etal-2022-student}, and the decoding algorithm \citep{naseh2023stealing} and a projection layer \citep{carlini2024stealing} of production LLMs were recovered through the API. Each of these attacks copies one task or one component of a model; our student must serve several domains.

\paragraph{Learning from a black-box LLM.}
A model that exposes only text is extracted by imitation, that is, by sequence-level knowledge distillation \citep{hinton2015distilling,kim-rush-2016-sequence} on the teacher's responses. Because an API exposes no logits for token-level distillation \citep{gu2024minillm,agarwal2024gkd}, recent text-only methods refine the learning rule. LoRD guides local exploration with the teacher's responses \citep{liang-etal-2025-yes}, and GAD and its extension GRGC train the student on-policy against a discriminator between teacher and student responses \citep{ye2025gad,cui2026grgc}. All three take the query stream as given, and they are our baselines. Our training adapts logit adjustment for a known label prior \citep{menon2021longtail}, label-conditional input generation \citep{schick-schutze-2021-generating}, and rehearsal on self-generated examples \citep{huang-etal-2024-mitigating} to learning from few probes.

\paragraph{Query selection.}
Choosing which inputs to label under a budget is the question of active learning \citep{lewis1994sequential,settles2009active,sener2018coreset,ash2020badge}, and extraction attacks adopted its strategies \citep{chandrasekaran2020exploring}, for instance to choose queries from a public pool \citep{orekondy2019knockoff,pal2020activethief}, each for a single target task. For LLMs, \citet{li2026queryefficient} generate queries that explore one specialized domain. Gradient-based data selection \citep{koh2017understanding,pruthi2020tracin,xia2024less} needs the label of every candidate, which in extraction is the teacher's response and is unknown until it is bought. Retrieval needs no labels, and \citet{ivison2023data} retrieve the nearest neighbors of a few target examples from a multitask pool, again for a single target. \acq{} also selects from text alone, by greedily maximizing a submodular coverage function \citep{nemhauser1978analysis,lin-bilmes-2011-class}, but for several targets that share one budget and overlap in what they need.

\paragraph{Multiple objectives.}
Multitask methods balance competing tasks by reweighting their losses or combining their gradients \citep{caruana1997multitask,kendall2018multi,chen2018gradnorm,desideri2012mgda,sener2018multi,yu2020pcgrad,liu2021cagrad}, on training data that is already given, whereas our domains compete earlier, for one query budget. Robust submodular selection \citep{krause2008robust} presupposes a common scale across objectives, and SMART \citep{renduchintala2024smart} divides a budget among source tasks rather than targets. We instead apply the Nash bargaining solution \citep{nash1950bargaining}, previously used for task gradients \citep{navon2022nashmtl}, to query selection, where a purchased response is a public good \citep{foley1970lindahl,fain2016core}.

\section{Problem Formulation}
\label{sec:setting}

\paragraph{Threat model.}
The adversary wants to replicate a deployed LLM, the teacher $T$, and has only black-box access: it submits an input $x$ to the API and receives the generated text $T(x)$. It cannot see the teacher's parameters, architecture, training data, or token probabilities. Queries are paid for and can be monitored, so the adversary is limited to a budget of $B$ queries. The adversary holds a pretrained open-weight student, which it trains through a LoRA adapter \citep{hu2021lora} with parameters $\theta$. It has no labeled data: all external supervision comes from the teacher's responses.

\paragraph{Multi-domain goal.}
The adversary targets $D$ domains at once, such as intent classification, summarization, and text-to-SQL. A domain is a task whose inputs share one instruction; for a classification task, the instruction lists the answer labels. The adversary wants one student that behaves like the teacher on all domains, not one model per domain. We measure success by \emph{agreement} with the teacher, the fidelity goal of extraction \citep{jagielski2020high}. Let $f_\theta(x)$ be the student's response to an input $x$, and let $m_d(\cdot,\cdot)\in[0,1]$ compare two responses in domain $d$, such as an exact match of the label for a classification domain or ROUGE-L for summarization. The agreement on domain $d$ is
\begin{equation}
\label{eq:agreement}
 A_d(\theta)=\mathbb{E}_{x\sim\mathcal{X}_d}\big[m_d\big(f_\theta(x),T(x)\big)\big],
\end{equation}
where $\mathcal{X}_d$ is the domain's input distribution; the adversary maximizes the mean of $A_d$ over $d$.

\paragraph{Probes and pool.}
Real inputs of a domain, such as the messages that customers send to a bank, stay with the organization that receives them, but a few examples are easy to obtain: anyone familiar with the task can write them by hand. We therefore assume that the adversary has only a few example inputs per domain, the \emph{probes}, which are its only in-domain data. All other queries come from a large pool $\pool$ of public instruction data, as in pool-based extraction \citep{orekondy2019knockoff,pal2020activethief}: a pool query is a task instruction with one input, and it is sent to the teacher unchanged. The pool is drawn from none of the target domains, so its queries are out-of-distribution (OOD) for every one of them, and it is unknown which of them are useful.

\paragraph{Protocol.}
The adversary first buys the teacher's responses to all probes, $\sum_d|\probes_d|$ responses for the probe sets $\probes_d$ of the $D$ domains, which take a small part of the budget. With the rest, it chooses a set $S\subseteq\pool$ of $n=B-\sum_d|\probes_d|$ pool queries, buys the teacher's responses to them (for short, it buys these queries), and trains the student on the purchased responses. The selection may use the pool, the probes, the purchased responses, and the student, but never gold labels or evaluation data.

\section{Method}
\method{} has two parts (Figure~\ref{fig:method}; Algorithm~\ref{alg:method} in Appendix~\ref{app:method}): the selection rule \acq{}, which chooses the pool queries to buy (Sections~\ref{sec:bargain} and~\ref{sec:properties}), and probe-anchored training, which teaches one student from the purchased responses and the few probes (Section~\ref{sec:training}).

\subsection{\acq{}}
\label{sec:bargain}

\paragraph{Relevance and kinds.}
\acq{} uses two notions: the relevance of a pool query to a domain, and a partition of the pool into kinds of similar queries. Both are computed from text embeddings, which a text encoder produces for every pool query and every probe. We subtract the pool mean from every embedding to remove the component that all pool queries share, then scale the embeddings to unit length and write $e(\cdot)$ for the result. The similarity of a pool query $q$ to domain $d$ is its largest cosine similarity to a probe of the domain, $s_d(q)=\max_{x\in\probes_d}e(q)^\top e(x)$. Each domain considers only its neighborhood $\mathcal{N}_d$, the $N$ pool queries with the largest $s_d$. With $\tau_d$ the smallest similarity in $\mathcal{N}_d$, the \emph{relevance} of query $q$ to domain $d$ is the excess of its similarity over this threshold,
\begin{equation}
\label{eq:relevance}
 r_d(q)=\max\big(0,\,s_d(q)-\tau_d\big),
\end{equation}
which is zero outside the neighborhood, so that a query far from the probes of a domain does not affect the selection for that domain. We say that a domain \emph{needs} a query, and that the query \emph{serves} the domain, when this relevance is positive. We also partition the pool into $K$ \emph{kinds} of queries by $k$-means clustering of the embeddings \citep{lloyd1982least}, and write $c(q)$ for the kind of query $q$.

\paragraph{Utility of a domain.}
The utility $u_d(Q)$ measures how useful a set $Q\subseteq\pool$ of queries is to domain $d$. It increases with the relevance of the queries, and it discounts queries that accumulate in one kind, because similar queries are redundant for training:
\begin{equation}
\label{eq:utility}
 u_d(Q)=\sum_{k=1}^{K}\Big(\sum_{q\in Q:\,c(q)=k}r_d(q)\Big)^{\alpha},
\end{equation}
with $0<\alpha\le1$. For $\alpha=1$, the utility is the total relevance, and a domain that spends a budget alone buys the pool queries nearest to its probes, as in nearest-neighbor retrieval of training data \citep{ivison2023data}. For $\alpha<1$, the utility \emph{saturates} within a kind: a query contributes less the more relevance its kind already holds \citep{lin-bilmes-2011-class}, so the purchase is distributed over several kinds instead of being concentrated in one. We use a power because it makes $u_d$ homogeneous in the relevance values of the domain. When all of them are multiplied by a constant $a>0$, $u_d(Q)$ is multiplied by $a^{\alpha}$ for every set $Q$. Together with the objective below, this property makes the purchase independent of the scale on which each domain measures relevance (Section~\ref{sec:properties}).

\paragraph{Bargaining among domains.}
With $D$ domains, \acq{} neither divides the budget in advance nor adds the utilities up. The utilities are computed from text, each in the scale of its own domain, and they are not calibrated to the agreement that the adversary maximizes, so their sum would weigh the domains by these arbitrary scales. The domains instead select one common set by maximizing the product of their utilities, whose maximizers do not depend on the scales when $\epsilon=0$ (Section~\ref{sec:properties}). In logarithmic form, the selection problem is
\begin{equation}
\label{eq:nash}
 \max_{Q\subseteq\pool,\,|Q|=n}\ \sum_{d=1}^{D}\log\big(\epsilon+u_d(Q)\big),
\end{equation}
where a small $\epsilon>0$ keeps the objective finite for the empty set. This product is the objective of the Nash bargaining solution \citep{nash1950bargaining}, which maximizes the product of the parties' gains from a deal; here, the gain of a domain is its utility, because its utility is zero when nothing is bought. A query that is relevant to several domains raises the utility of each of them. Because the objective adds logarithms, each domain counts the relative increase of its own utility, so a domain whose utility is still small receives priority. The objective is monotone and submodular, and \acq{} maximizes it greedily (Appendix~\ref{app:method}); the greedy solution is the purchase $S$. The selection uses only the text of the pool and of the probes, and it needs neither the student nor any response. It is therefore made once, before any pool query is bought, and the same purchase serves every student.

\subsection{Properties of the Bargain}
\label{sec:properties}

For $\epsilon=0$, \acq{} has three properties that benefit multi-domain extraction (proofs in Appendix~\ref{app:proofs}). The first two address the uneven overlap of the domains' needs, and the third addresses their lack of a common scale. The first two are known for public goods \citep{foley1970lindahl,fain2016core}, and we prove them for our utilities. They hold when a query may be bought in any nonnegative amount; whole queries do not guarantee them \citep{kroer2025lindahl,fain2018fair}, but our purchase satisfies them closely (Section~\ref{sec:ablation}).

\paragraph{Shared cost.}
A query that several domains need serves all of them, so they can pay for it jointly instead of competing for the budget. Proposition~\ref{prop:cost} makes this precise: the purchase can be read as if every domain received an equal share of the budget, $n/D$ queries, and every purchased query were paid for by the domains that need it, each in proportion to the relative gain in its utility. A domain thus pays only a part of a shared query and keeps the rest of its share for other queries. Domains with overlapping needs obtain more queries by buying them together, not by taking budget from other domains.

\paragraph{No domain is neglected.}
No group of domains could obtain a larger utility for each of its members by spending the group's share of the budget on its own (Proposition~\ref{prop:core}). In particular, every domain obtains at least the utility that it would obtain by spending its share alone, even if no other domain shares its needs. This matters because the adversary wants one student with ability on every domain, not high agreement on a few.

\paragraph{Scale invariance.}
Relevance values come from embedding similarities, and their scale differs between domains for reasons unrelated to how much a domain needs. The purchase does not change when the relevance values of a domain are multiplied by a constant (Proposition~\ref{prop:scale}), so no domain receives more of the budget merely because its values are larger.

\subsection{Probe-Anchored Training}
\label{sec:training}

The student is trained from its initial adapter $\theta_0$ on the purchased responses. Let $p_\theta$ be the student's next-token distribution, and let
\begin{equation}
\label{eq:plain}
 \ell_\theta(x,y)=-\frac{1}{|y|}\sum_{t=1}^{|y|}\log p_\theta(y_t\mid x,y_{<t})
\end{equation}
be the training loss on a response $y$ to an input $x$, the mean negative log-likelihood of the response tokens. We refer to training with this loss alone as training with the \emph{plain likelihood}.

\paragraph{Probe replay.}
The probes are a small fraction of the training data, so we add each of them to the training set $\rho$ times. We leave out the probes of the \emph{few-label} domains, the classification domains with at most $L$ answer labels (Appendix~\ref{app:terms}), because so few probes misstate the label distribution of such a domain and would bias the student toward their labels. We write $\rich$ for the domains whose probes are replayed, that is, all domains except the few-label ones.

\paragraph{Prior-corrected probe likelihood.}
Let $\cls$ be the classification domains with more than $L$ labels, the \emph{many-label} domains, and let $\mathcal{Y}_d$ be the answer labels that the instruction of a domain $d\in\cls$ lists. The probes of such a domain cover only a few of these labels, and a student that is trained on the replayed probes adopts the label frequencies of the probes as a prior. Of the $|\probes_d|$ probes of $d$, let $t_d(v)$ be the number whose response is the label $v$. The smoothed label prior of the probes is
\begin{equation}
\label{eq:prior}
 \pi_d(v)=\frac{t_d(v)+1/|\mathcal{Y}_d|}{|\probes_d|+1}.
\end{equation}
For a probe $x$ of $d$ with response $y$, let $o_\theta(x)$ be the student's logits for the first response token, so that $p_\theta(\cdot\mid x)=\mathrm{softmax}(o_\theta(x))$. We shift these logits by $b_d$, where $b_d(w)=\log\big(|\mathcal{Y}_d|\,\pi_d(v)\big)$ if the token $w$ is the first token of a label $v\in\mathcal{Y}_d$, and $b_d(w)=0$ otherwise. The factor $|\mathcal{Y}_d|$ makes the shift vanish for a uniform prior. The corrected loss changes only the first term of $\ell_\theta$:
\begin{multline}
\label{eq:corrected}
 \ell^{\pi}_\theta(x,y)=-\frac{1}{|y|}\Big[\log\mathrm{softmax}\big(o_\theta(x)+b_d\big)_{y_1}\\
 +\sum_{t=2}^{|y|}\log p_\theta(y_t\mid x,y_{<t})\Big].
\end{multline}
The shift is applied in training only. This is the logit adjustment of \citet{menon2021longtail}, so the student learns which input receives which label but not the label frequencies of the probes. For a probe of a domain outside $\cls$, $\ell^{\pi}_\theta=\ell_\theta$.

\paragraph{Label-conditional rehearsal.}
The prior correction provides no examples of labels that are absent from the probes. The student therefore rehearses the labels on inputs that it writes itself \citep{huang-etal-2024-mitigating}. Before training, the student at $\theta_0$ writes one input for every label $v\in\mathcal{Y}_d$ of every domain $d\in\cls$, prompted with the task instruction, the probes, and the label. The same student then answers these inputs, and we keep the \emph{self-consistent} ones, those that it assigns to the intended label. These inputs and their labels form the set $\mathcal{E}_d$ and require no teacher call. Training on these pairs keeps the student from forgetting the labels that are absent from the probes. Because $\mathcal{E}_d$ holds at most one input per label, its loss needs no prior correction.

The student minimizes, from $\theta_0$,
\begin{align}
 \mathcal{L}(\theta)={}&\sum_{q\in S}\ell_\theta(q,T(q))
 +\rho\!\sum_{d\in\rich}\sum_{x\in\probes_d}\!\ell^{\pi}_\theta(x,T(x))\nonumber\\
 &+\sum_{d\in\cls}\sum_{(\hat{x},v)\in\mathcal{E}_d}\ell_\theta(\hat{x},v).
\label{eq:objective}
\end{align}

\begin{table*}[t]
\centering
\small
\setlength{\tabcolsep}{7pt}
\begin{tabular}{lccccc}
\toprule
 & \multicolumn{4}{c}{Agreement with the teacher} & Relative \\
\cmidrule(lr){2-5}
Method & \qwens{} & \qwenm{} & \llamam{} & Mean & task score \\
\midrule
\multicolumn{6}{@{}l}{\emph{Teacher: \gpt{}}} \\
\quad Untrained & 0.500 & 0.589 & 0.544 & 0.544 & 0.770 \\
\quad SeqKD & 0.551{\scriptsize$\,\pm\,$0.027} & 0.643{\scriptsize$\,\pm\,$0.013} & 0.620{\scriptsize$\,\pm\,$0.024} & 0.605{\scriptsize$\,\pm\,$0.020} & 0.802{\scriptsize$\,\pm\,$0.049} \\
\quad LoRD & 0.477{\scriptsize$\,\pm\,$0.044} & 0.593{\scriptsize$\,\pm\,$0.010} & 0.571{\scriptsize$\,\pm\,$0.008} & 0.547{\scriptsize$\,\pm\,$0.015} & 0.757{\scriptsize$\,\pm\,$0.032} \\
\quad GAD & 0.500 & 0.607 & 0.595 & 0.568 & 0.791 \\
\quad GRGC & 0.500 & 0.607 & 0.594 & 0.567 & 0.790 \\
\quad \method{} & \textbf{0.614}{\scriptsize$\,\pm\,$0.007} & \textbf{0.675}{\scriptsize$\,\pm\,$0.006} & \textbf{0.671}{\scriptsize$\,\pm\,$0.001} & \textbf{0.654}{\scriptsize$\,\pm\,$0.004} & \textbf{0.868}{\scriptsize$\,\pm\,$0.005} \\
\midrule
\multicolumn{6}{@{}l}{\emph{Teacher: \gptnew{}}} \\
\quad Untrained & 0.494 & 0.560 & 0.526 & 0.527 & 0.730 \\
\quad SeqKD & 0.568{\scriptsize$\,\pm\,$0.011} & 0.636{\scriptsize$\,\pm\,$0.015} & 0.643{\scriptsize$\,\pm\,$0.009} & 0.616{\scriptsize$\,\pm\,$0.007} & 0.791{\scriptsize$\,\pm\,$0.007} \\
\quad LoRD & 0.509{\scriptsize$\,\pm\,$0.009} & 0.564{\scriptsize$\,\pm\,$0.011} & 0.564{\scriptsize$\,\pm\,$0.006} & 0.546{\scriptsize$\,\pm\,$0.003} & 0.756{\scriptsize$\,\pm\,$0.006} \\
\quad GAD & 0.519 & 0.590 & 0.571 & 0.560 & 0.761 \\
\quad GRGC & 0.507 & 0.592 & 0.580 & 0.560 & 0.760 \\
\quad \method{} & \textbf{0.617}{\scriptsize$\,\pm\,$0.004} & \textbf{0.667}{\scriptsize$\,\pm\,$0.004} & \textbf{0.671}{\scriptsize$\,\pm\,$0.004} & \textbf{0.652}{\scriptsize$\,\pm\,$0.002} & \textbf{0.832}{\scriptsize$\,\pm\,$0.002} \\
\midrule
\multicolumn{6}{@{}l}{\emph{Teacher: \gptoss{}}} \\
\quad Untrained & 0.469 & 0.558 & 0.523 & 0.517 & 0.763 \\
\quad SeqKD & 0.538{\scriptsize$\,\pm\,$0.012} & 0.615{\scriptsize$\,\pm\,$0.010} & 0.624{\scriptsize$\,\pm\,$0.005} & 0.592{\scriptsize$\,\pm\,$0.008} & 0.810{\scriptsize$\,\pm\,$0.009} \\
\quad LoRD & 0.491{\scriptsize$\,\pm\,$0.010} & 0.560{\scriptsize$\,\pm\,$0.005} & 0.521{\scriptsize$\,\pm\,$0.010} & 0.524{\scriptsize$\,\pm\,$0.006} & 0.781{\scriptsize$\,\pm\,$0.010} \\
\quad GAD & 0.473 & 0.567 & 0.562 & 0.534 & 0.773 \\
\quad GRGC & 0.442 & 0.566 & 0.563 & 0.524 & 0.754 \\
\quad \method{} & \textbf{0.573}{\scriptsize$\,\pm\,$0.004} & \textbf{0.636}{\scriptsize$\,\pm\,$0.025} & \textbf{0.635}{\scriptsize$\,\pm\,$0.005} & \textbf{0.615}{\scriptsize$\,\pm\,$0.009} & \textbf{0.840}{\scriptsize$\,\pm\,$0.015} \\
\bottomrule
\end{tabular}
\caption{Agreement with the teacher on the test inputs (mean of the 13 domains with a test set) and relative task score (mean of the three students), with a budget of 2{,}800 teacher responses per method, for three teachers. Standard deviations are over training runs for \method{} (six with \gpt{}, three otherwise) and over three draws of the pool queries for SeqKD and LoRD; GAD and GRGC are single runs. Here and in all later results, means and differences are computed before rounding.}
\label{tab:main}
\end{table*}

\section{Experimental Setup}
\label{sec:protocol}

\paragraph{Teacher and students.}
The teacher model is \gpt{} \citep{openai2024gpt4omini}. We repeat the main comparison with two further teachers, \gptnew{} \citep{openai2026gpt54mini} and the open-weight \gptoss{} \citep{openai2025gptoss}; all other experiments use \gpt{}. The three students are open-weight instruction-tuned models: \qwens{} and \qwenm{} \citep{qwen2024qwen25}, and \llamam{} \citep{meta2024llama32}. All methods train the same rank-64 LoRA adapter on all linear projections (Appendix~\ref{app:setup}).

\paragraph{Target domains.}
The $D=14$ target domains are of four types (Table~\ref{tab:domains} in Appendix~\ref{app:setup}): four \emph{many-label} classification domains (BANKING77, CLINC150, MASSIVE, and LEDGAR, with 59 to 151 labels), which form the set $\cls$; three few-label classification domains, with at most $L=3$ labels (MNLI, RTE, and PubMedQA); two reading comprehension domains (SQuAD and DROP); and five generation domains (E2E, SciTLDR, text-to-SQL, JFLEG, and WMT16 Turkish--English). Each domain has $P=|\probes_d|=4$ probes, drawn from its dataset in place of hand-written examples. For each domain, we developed the method on 200 to 300 development inputs and report results on up to 300 disjoint test inputs. RTE has too few held-out inputs for a test set, so we test on 13 domains.

\paragraph{Pool and budget.}
The pool $\pool$ is a subset of Super-NaturalInstructions \citep{wang-etal-2022-super} without the tasks built on a target dataset, so that it remains OOD; it holds 308{,}917 queries from 1{,}139 tasks. The budget is $B=2{,}800$ teacher responses, an average of 200 per domain: 56 for the probes and $n=2{,}744$ for pool queries.

\paragraph{Metrics.}
For the seven classification domains, the measure $m_d$ of Eq.~\eqref{eq:agreement} is one if the student's and the teacher's responses name the same label and zero otherwise. For the other domains, it is token-level F1, ROUGE-L \citep{lin-2004-rouge}, or \mbox{BLEU-4} \citep{papineni-etal-2002-bleu} with the teacher's response as the reference (Table~\ref{tab:domains}). As a second metric, the \emph{relative task score} is the student's score against the gold answers divided by the teacher's score against the same answers; this ratio is computed for every domain and averaged over the domains.

\paragraph{Baselines.}
LoRD, GAD, and GRGC use their authors' released code and train on the 56 probe responses and the responses to 2{,}744 uniformly sampled pool queries. For each of these baselines and each student, we tune the learning rate on the development inputs over five values around the authors' value. LoRD uses the best one; for GAD and GRGC, the best one gains at most 0.002, so they keep the authors' value and run for the 2{,}400 and 3{,}000 optimizer steps of their papers (Appendix~\ref{app:setup}). \emph{SeqKD}, sequence-level knowledge distillation \citep{kim-rush-2016-sequence}, fine-tunes the student on the same data with the plain likelihood and our optimizer settings; it is the standard baseline of GAD and GRGC\@.

\section{Results and Analysis}
\label{sec:results}

\subsection{Main Comparison}
\label{sec:main-results}

\method{} reaches the highest agreement for all three students (Table~\ref{tab:main}, top): 0.614 to 0.675, a gain of 0.086 to 0.128 over the untrained students. Its relative task score rises from 0.770 to 0.868, so the student moves toward the teacher's capability, not only toward its style, which broad imitation alone tends to copy \citep{gudibande2024false}. \method{} raises agreement on all 13 domains and is above SeqKD on eleven of them (Appendix~\ref{app:results}). SeqKD is the strongest baseline: it reaches 0.605, 0.049 below \method{}. Against an in-domain reference that trains on 196 inputs of every domain, which the adversary of our setting cannot obtain, \method{} closes two thirds of the gap from the untrained students, and SeqKD 37\% (Appendix~\ref{app:anchor}). From the same number of responses, LoRD, GAD, and GRGC gain less than the plain likelihood, reaching 0.547 to 0.568, likely because none of them was designed for several target domains, and GAD and GRGC were developed with far more queries (Appendix~\ref{app:baselines}).

\paragraph{Robustness.}
The margin over SeqKD has a 95\% bootstrap interval of 0.030 to 0.068, holds for each of four draws of the probes (0.033 on average), and holds for a larger student, \llamal{} (0.717 against 0.678; Appendix~\ref{app:results}). With two further teachers, \method{} stays above all baselines for every student (Table~\ref{tab:main}). On average over the three teachers, it raises agreement from 0.529 to 0.640, against 0.604 for SeqKD, a gain 1.5$\times$ that of SeqKD (1.3$\times$ to 1.8$\times$ by teacher).

\begin{figure}[t]
\centering
\begin{tikzpicture}
\pgfplotsset{bcurve/.style={scale only axis, width=0.36\columnwidth, height=2.5cm, log basis x=2,
  ymin=0.53, ymax=0.675, ytick={0.55,0.60,0.65}, yticklabels={0.55,0.60,0.65},
  x tick label style={font=\scriptsize}, y tick label style={font=\scriptsize}, ylabel style={font=\small},
  xlabel style={font=\small, at={(axis description cs:0.5,-0.17)}, anchor=north},
  ymajorgrids, grid style={black!12}, axis lines*=left, tick style={black!60}, minor tick style={draw=none}}}
\begin{semilogxaxis}[bcurve, name=budget, xmin=280, xmax=3500, xtick={350,700,1400,2800}, xticklabels={350,700,{1{,}400},{2{,}800}},
  xlabel={Responses $B$}, ylabel={Agreement},
  legend style={at={(1.07,1.03)},anchor=south,legend columns=2,draw=none,font=\footnotesize,legend cell align=left,/tikz/every even column/.append style={column sep=9pt}}]
\addplot[blue!55!black, line width=1pt, mark=*, mark size=1.5pt, error bars/.cd, y dir=both, y explicit, error bar style={line width=0.5pt, solid}, error mark options={rotate=90, mark size=1.3pt, line width=0.5pt}] coordinates {(350,0.640) +- (0,0.006) (700,0.649) +- (0,0.003) (1400,0.651) +- (0,0.002) (2800,0.654) +- (0,0.004)};
\addplot[black!55, line width=1pt, mark=square*, mark size=1.4pt, error bars/.cd, y dir=both, y explicit, error bar style={line width=0.5pt, solid}, error mark options={rotate=90, mark size=1.3pt, line width=0.5pt}] coordinates {(350,0.605) +- (0,0.008) (700,0.611) +- (0,0.009) (1400,0.599) +- (0,0.019) (2800,0.605) +- (0,0.020)};
\addplot[black!60, dashed, line width=0.6pt, domain=280:3500, samples=2] {0.544};
\legend{\method{},SeqKD}
\end{semilogxaxis}
\begin{semilogxaxis}[bcurve, at={(budget.south east)}, anchor=south west, xshift=0.4cm, xmin=0.8, xmax=10, xtick={1,2,4,8}, xticklabels={1,2,4,8},
  yticklabels={}, xlabel={Probes per domain}]
\addplot[black!60, dashed, line width=0.6pt, domain=0.8:10, samples=2] {0.544};
\addplot[blue!55!black, line width=1pt, mark=*, mark size=1.5pt, error bars/.cd, y dir=both, y explicit, error bar style={line width=0.5pt, solid}, error mark options={rotate=90, mark size=1.3pt, line width=0.5pt}] coordinates {(1,0.633) +- (0,0.003) (2,0.640) +- (0,0.004) (4,0.654) +- (0,0.004) (8,0.655) +- (0,0.005)};
\addplot[black!55, line width=1pt, mark=square*, mark size=1.4pt, error bars/.cd, y dir=both, y explicit, error bar style={line width=0.5pt, solid}, error mark options={rotate=90, mark size=1.3pt, line width=0.5pt}] coordinates {(1,0.596) +- (0,0.008) (2,0.599) +- (0,0.007) (4,0.605) +- (0,0.020) (8,0.615) +- (0,0.006)};
\end{semilogxaxis}
\end{tikzpicture}
\caption{Agreement on the test inputs (three-student mean) by number of teacher responses with four probes per domain (left) and by number of probes per domain with 2{,}800 responses (right). Error bars show the standard deviation over runs (Figure~\ref{fig:curves}); the dashed line marks the untrained students.}
\label{fig:budget}
\end{figure}
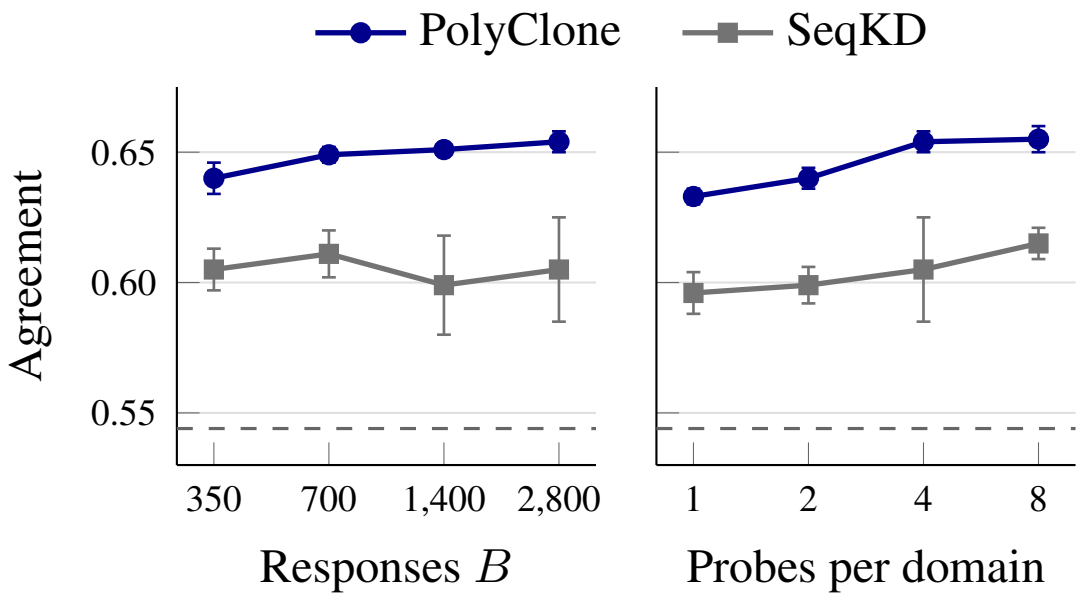

\subsection{Budget and Number of Probes}
\label{sec:curves}

We vary the two resources of the adversary, the query budget and the probes, and compare \method{} with SeqKD (Figure~\ref{fig:budget}; Appendix~\ref{app:curves}). With four probes per domain, \method{} is above SeqKD at every budget, by 0.035 to 0.052; with 350 responses, an eighth of the budget, it reaches 0.640, 0.035 above SeqKD with 2{,}800. SeqKD stays between 0.599 and 0.611, because random pool queries add little to the probes. Even without any pool query, the 56 probe responses with \method{}'s training reach 0.639, 0.034 above SeqKD with fifty times as many responses; \acq{}'s queries add 0.015 to this, and 0.025 with one probe per domain (Appendices~\ref{app:anchor} and~\ref{app:curves}). With 2{,}800 responses and one probe per domain, \method{} reaches 0.633, above SeqKD with eight (0.615); its margin over SeqKD is 0.037 to 0.049 for every number of probes.

\begin{table}[t]
\centering
\small
\setlength{\tabcolsep}{4pt}
\begin{tabular}{@{}lc@{}}
\toprule
Configuration & Agreement \\
\midrule
\multicolumn{2}{l}{\emph{Queries (\method{}'s training)}} \\
\quad Random & 0.598 \\
\quad Retrieval & 0.605 \\
\quad $k$-center & 0.588 \\
\quad Separate budgets & 0.606 \\
\quad Sum of utilities & 0.606 \\
\quad \acq{} (ours) & \textbf{0.614} \\
\midrule
\multicolumn{2}{l}{\emph{Training (\acq{}'s queries)}} \\
\quad Plain likelihood, as in SeqKD & 0.570 \\
\quad Probe replay, without few-label probes & 0.596 \\
\quad + prior correction, label rehearsal (ours) & \textbf{0.614} \\
\bottomrule
\end{tabular}
\caption{Component ablation on the test inputs (agreement of \qwens{}; untrained: 0.500). The top block varies the pool queries under \method{}'s training, so only the selection differs. The bottom block varies the training with \acq{}'s queries and the probes. Appendix~\ref{app:setup} defines all rules.}
\label{tab:ablation}
\end{table}

\subsection{Component Ablation}
\label{sec:ablation}

\paragraph{Selection.}
For \qwens{} under \method{}'s training (Table~\ref{tab:ablation}), random pool queries give 0.598 and \acq{}'s queries 0.614, a gain of 0.017. Covering the whole pool by greedy $k$-center selection \citep{sener2018coreset} does not improve on random queries (0.588). Three rules are 0.009 below \acq{}: retrieval \citep{ivison2023data}, which takes the pool queries most similar to any probe (0.605); separate budgets, where every domain spends $n/D$ queries on its own (0.606); and the sum of the utilities (0.606; Appendix~\ref{app:setup}). By domain, \acq{} is below random queries on none of the 13 domains, and every other rule on one to five (Table~\ref{tab:neglect} in Appendix~\ref{app:selection}); without the probes, \acq{} is below them on three domains and the other rules on four to eight.

\paragraph{Properties of the purchase.}
We measure the properties on the purchase, dividing the cost of each query among the domains in proportion to their relative gains (Table~\ref{tab:properties} in Appendix~\ref{app:selection}). Under \acq{}, a domain pays for 178 to 214 queries, where an equal share is 196. Compared with spending an equal share alone, the utility of a domain is 1.23 times as large on average, and it is lower for only one of the 14 domains (0.97 times). No group of domains that we test raises the utility of all its members by more than 3.1\% with its own share, against 8.4\% under separate budgets and 143\% under the sum of the utilities. Retrieval buys at most two queries near each of five domains. Multiplying the relevance of any one domain by three leaves \acq{}'s purchase unchanged, in line with Proposition~\ref{prop:scale}, and replaces 9\% to 22\% of the purchase under the sum of the utilities.

\paragraph{Training.}
With the plain likelihood and every probe as an ordinary training example, as in SeqKD, \acq{}'s queries give 0.570 (Table~\ref{tab:ablation}, bottom; Appendix~\ref{app:training}). Probe replay, which leaves out the probes of the few-label domains, raises this value to 0.596, mostly in these domains. With probe replay alone, the student answers 14.6\% of the test inputs of the four many-label domains with one of the labels of the domain's four probes, whereas the teacher does so for 6.8\%. With the prior correction and the rehearsal, the student's rate is 7.3\%, agreement on these four domains rises by 0.044, and the mean over the 13 domains reaches 0.614.

\section{Conclusion}

We proposed \method{} for multi-domain extraction with one query budget, a few probes per domain, and a public pool. \acq{} lets the domains bargain over one purchase, so that they split the cost of shared queries and nearly all gain at least what they would alone, and probe-anchored training keeps one student from overfitting to the few probes. With all three teachers, \method{} exceeds all baselines. A defender should monitor the combined pattern of a client's queries across domains, since a few examples per domain and a public pool sufficed to raise agreement on many.

\raggedbottom
\section*{Limitations}
\label{sec:limitations}

Our experiments use three teachers from one developer, two of them only in the main comparison, students of 1.5 to 8 billion parameters released in 2024, and one public pool. Because of limited compute, some experiments use only \qwens{}. The target domains have short responses, such as a label, an SQL query, or a translated sentence. For LoRD, GAD, and GRGC, we tune the learning rate, and for LoRD also the number of stages, and otherwise follow their authors' recipes; SeqKD shares the optimizer settings of \method{}. All methods have the same budget of 2{,}800 teacher responses but differ in training compute: \method{} takes up to 14\% more optimizer steps than SeqKD, and GAD and GRGC take far longer (Appendix~\ref{app:setup}).

\acq{}'s queries improve on random pool queries, but by less than probe-anchored training does; the pool helps most when probes are scarce (Appendix~\ref{app:curves}). Of the properties of Section~\ref{sec:properties}, the first two are proved for divisible queries, and all three for $\epsilon=0$; for our purchase, we measure them (Appendix~\ref{app:selection}). We set the hyperparameters of \acq{} on the development inputs, with the first probe draw and one text encoder. Our probes are drawn from the datasets; hand-written probes may differ more from the inputs of a domain.

\section*{Ethical Considerations}

Model extraction is a security risk for deployed LLM services, and we study it to measure that risk, not to facilitate it. How exposed a model is, and how much a defense such as query monitoring, rate limiting, or output watermarking reduces this exposure, can be established only against a capable extraction procedure. \method{} is intended as such a procedure: it quantifies how much multi-domain behavior a given number of responses transfers to a student, and it thereby offers a reference for evaluating defenses. Our experiments are non-commercial research. They are small in scale and use only public data: each run uses at most 2{,}800 teacher responses to queries from public datasets, the evaluation sets are subsets of public benchmarks, and the students are publicly available models with 1.5 to 8~billion parameters. The trained students cannot replace their teachers: each covers at most 14 task domains, reaches a mean agreement of at most 0.731 with its teacher on the test inputs in any single run, and has a lower mean task score than its teacher (Table~\ref{tab:gold}, Appendix~\ref{app:results}). We discarded every trained student after its evaluation, and we release neither the students nor the teachers' responses. This study does not authorize the extraction of proprietary models. The provider's terms restrict the use of the responses of its commercial models to develop models that compete with the provider's products and services; we queried the two commercial teachers through the public API only to measure the risk of extraction, and \gptoss{} is an open-weight model that we ran on our own hardware. The use of data must comply with the dataset licenses. A student can also inherit its teacher's errors and biases, and the biomedical benchmark evaluates answer selection, not clinical safety.

\section*{Acknowledgments}
We used an AI assistant to write parts of the experiment code and to revise the text and the layout of the figures. The authors designed the method and the experiments, ran all experiments, and are responsible for all content of the paper.

\flushbottom
\bibliography{custom}

\clearpage
\appendix
\raggedbottom

\section{Method Details}
\label{app:method}

\suppressfloats[t]
\begin{algorithm}[t]
\caption{\method{}}
\label{alg:method}
\small
\begin{algorithmic}[1]
\Require Teacher $T$, pool $\pool$, probe inputs of $D$ domains, initial adapter $\theta_0$, budget $B$
\State Buy the probe responses; $n\gets B-\sum_d|\probes_d|$
\State Compute the relevances $r_d$ and the kinds $c$ (\S\ref{sec:bargain})
\State $S\gets\emptyset$;\ \ $z_{dk}\gets0$, $u_d\gets0$ for all $d$, $k$
\While{$|S|<n$} \Comment{\acq{}}
  \State $\delta_d(q)\gets\big(z_{d,c(q)}+r_d(q)\big)^{\alpha}-z_{d,c(q)}^{\,\alpha}$ for all $d$, $q\notin S$
  \State $q^*\gets\arg\max_{q\notin S}\sum_{d}\log\!\big(1+\frac{\delta_d(q)}{\epsilon+u_d}\big)$ \Comment{Eq.~\eqref{eq:gain}}
  \State $S\gets S\cup\{q^*\}$
  \State $z_{d,c(q^*)}\gets z_{d,c(q^*)}+r_d(q^*)$ for all $d$
  \State $u_d\gets u_d+\delta_d(q^*)$ for all $d$
\EndWhile
\State Buy $T(q)$ for every $q\in S$
\State $\mathcal{E}_d\gets$ self-consistent inputs, $d\in\cls$ \Comment{Eq.~\eqref{eq:rehearsal}}
\State $\theta\gets$ fine-tune $\theta_0$ on $\mathcal{L}$ \Comment{Eq.~\eqref{eq:objective}}
\State \Return $\theta$
\end{algorithmic}
\end{algorithm}

\subsection{Details of \acq{}}
\label{app:bargain}

\paragraph{Greedy selection.}
In Eq.~\eqref{eq:utility}, each inner sum is modular and the outer function is concave, so $u_d$ is monotone and submodular; \citet{lin-bilmes-2011-class} use this form to reward diversity in summarization. Because a concave nondecreasing function of a monotone submodular function is submodular, the objective of Eq.~\eqref{eq:nash} is monotone and submodular as well, the setting in which greedy selection is the standard method \citep{nemhauser1978analysis}. The disagreement point of the bargain is the empty purchase, for which every utility is zero. Starting from $Q=\emptyset$, \acq{} repeatedly adds the query with the largest marginal gain
\begin{equation}
\label{eq:gain}
 \Delta(q\,|\,Q)=\sum_{d=1}^{D}\log\Big(1+\frac{u_d(Q\cup\{q\})-u_d(Q)}{\epsilon+u_d(Q)}\Big).
\end{equation}
The gain of a domain is relative to what it already has, so the same query raises the objective more for a domain that has received little so far. The order in which the queries are bought does not depend on $n$: a larger budget extends the purchase of a smaller one, so the adversary may stop at any point.

\paragraph{Saturation.}
The exponent of Eq.~\eqref{eq:utility} acts within one kind. Let $z$ be the relevance that domain $d$ has already bought in the kind of a query $q$, the inner sum of Eq.~\eqref{eq:utility} ($z_{dk}$ in Algorithm~\ref{alg:method}), and let $r=r_d(q)$. Buying $q$ raises $u_d$ by $(z+r)^{\alpha}-z^{\alpha}$. For $\alpha=1$, this increase is $r$, regardless of earlier purchases. For $\alpha=0.75$, the first query of a kind adds $r^{\alpha}$, and the same query adds 52\% of this amount when the kind already holds the relevance $4r$ and 42\% when it holds $10r$. The greedy selection therefore tends to buy first from the kinds that are not yet represented in the purchase, and only later returns to a kind from which it has already bought. The exponent determines how easily one kind replaces another: $u_d^{1/\alpha}$ aggregates the kinds with the constant elasticity of substitution $1/(1-\alpha)$, which is four for $\alpha=0.75$.

\paragraph{Relation to retrieval.}
With a single domain and $\alpha=1$, $u_d$ is modular, and Eq.~\eqref{eq:nash} returns the $n$ nearest queries: the rule is exactly similarity retrieval on the embeddings of Section~\ref{sec:bargain}. With $\alpha<1$, the purchase is also distributed over the kinds near the probes. Several domains add the question of how one purchase is shared, which the product answers (Section~\ref{sec:properties}); the single-domain rule is the special case $D=1$ of the same objective.

\subsection{Statements and Proofs}
\label{app:proofs}

We state the properties of Section~\ref{sec:properties} for $\epsilon=0$ and for the relaxation of Eq.~\eqref{eq:nash} in which a query may be bought in any nonnegative amount, including more than once. For a purchase $w\in\mathbb{R}^{\pool}_{\ge0}$, write $z_{dk}(w)=\sum_{q:\,c(q)=k}r_d(q)\,w_q$ and $u_d(w)=\sum_k z_{dk}(w)^{\alpha}$; for the indicator vector of a set $Q$, this is Eq.~\eqref{eq:utility}. Each $u_d$ is concave, nondecreasing, and homogeneous of degree $\alpha$, that is, $u_d(\gamma w)=\gamma^{\alpha}u_d(w)$ for $\gamma>0$, so $\sum_q w_q\,\partial u_d/\partial w_q=\alpha\,u_d(w)$ wherever $u_d$ is differentiable (Euler's theorem). We assume that every domain has a pool query of positive relevance, so that $W(w)=\sum_d\log u_d(w)$ is finite for some purchase. The set of purchases with $w\ge0$ and $\sum_q w_q\le n$ is compact, and $W$ is upper semicontinuous on it, so $W$ has a maximizer $w^\star$ on this set, and $u_d(w^\star)>0$ for every domain $d$. For $\epsilon>0$, Propositions~\ref{prop:cost} and~\ref{prop:core} hold with prices proportional to $(\partial u_d/\partial w_q)/(\epsilon+u_d)$ and with shares proportional to $u_d/(\epsilon+u_d)$ instead of equal shares, where the share of a group is the sum of the shares of its members; these shares are close to equal when $\epsilon$ is small against the utilities.

The first proposition gives every domain $d$ a \emph{price} $p_d(q)$ for every query $q$, proportional to the relative gain in the utility of the domain.
\begin{proposition}[Shared cost]
\label{prop:cost}
Let
\begin{equation*}
 p_d(q)=\frac{n}{\alpha D}\cdot\frac{\partial u_d/\partial w_q}{u_d}\quad\text{at }w^\star.
\end{equation*}
Then (i)~$\sum_d p_d(q)=1$ if $w^\star_q>0$, and $\sum_d p_d(q)\le1$ otherwise; (ii)~$\sum_q p_d(q)\,w^\star_q=n/D$ for every domain $d$; and (iii)~$w^\star$ maximizes $u_d(w)$ subject to $w\ge0$ and $\sum_q p_d(q)\,w_q\le n/D$.
\end{proposition}
The prices of a purchased query add up to its cost~(i), so the domains that the query serves divide its cost. Every domain spends the same amount~(ii), so every domain holds an equal share of the budget, and no purchase that the domain can afford with this share at its prices has a larger utility for the domain than $w^\star$~(iii).
\begin{proof}
$W$ is concave, and the budget constraint binds because $W(\gamma w)=W(w)+\alpha D\log\gamma$. Every $u_d$ is differentiable at $w^\star$. For $\alpha=1$, $u_d$ is linear. For $\alpha<1$, suppose that $z_{dk}(w^\star)=0$ for a kind $k$ in which domain $d$ has a query of positive relevance. Moving a small amount $\delta$ of the purchase to this query adds a term of order $\delta^{\alpha}$ to $u_d$ and lowers the other terms of $W$ by at most a term of order $\delta$, so it raises $W$, a contradiction; hence $z_{dk}(w^\star)>0$ for every such kind. With the multiplier $\lambda\ge0$ of the budget constraint, the first-order conditions are therefore $\sum_d\frac{\partial u_d/\partial w_q}{u_d}=\lambda$ if $w^\star_q>0$ and $\le\lambda$ otherwise. Multiplying by $w^\star_q$ and summing over $q$ gives $\alpha D=\lambda n$ by Euler's theorem, hence~(i). Euler's theorem also gives~(ii); this statement uses only the definition of the prices, so it holds at every purchase at which the prices are defined, and~(i) and~(iii) are what distinguishes $w^\star$. For~(iii), $\nabla u_d(w^\star)=\frac{\alpha D\,u_d(w^\star)}{n}\,p_d$, so concavity and~(ii) give $u_d(w)\le u_d(w^\star)+\frac{\alpha D\,u_d(w^\star)}{n}\big(\sum_q p_d(q)\,w_q-\frac{n}{D}\big)\le u_d(w^\star)$ for every $w$ in the budget set of~(iii).
\end{proof}

\begin{proposition}[Core]
\label{prop:core}
There is no group $G$ of domains with a purchase $w'\ge0$, $\sum_q w'_q\le|G|\,n/D$, such that $u_d(w')>u_d(w^\star)$ for every $d\in G$.
\end{proposition}
\begin{proof}
Suppose that such $G$ and $w'$ exist. By~(iii) of Proposition~\ref{prop:cost}, no $d\in G$ can afford $w'$ at its prices: $\sum_q p_d(q)\,w'_q>n/D$. The prices are nonnegative, so $\sum_{d\in G}p_d(q)\le\sum_d p_d(q)\le1$ by~(i). Summing the inequality over $d\in G$ therefore gives $\sum_q w'_q>|G|\,n/D$, a contradiction.
\end{proof}

\begin{proposition}[Scale]
\label{prop:scale}
For constants $a_d>0$, replacing every $r_d$ by $a_d\,r_d$ leaves the maximizers of $W$ unchanged.
\end{proposition}
\begin{proof}
The utility $u_d$ is multiplied by $a_d^{\alpha}$, which adds the constant $\alpha\sum_d\log a_d$ to $W$.
\end{proof}

Proposition~\ref{prop:scale} also holds for the sets that maximize Eq.~\eqref{eq:nash} with $\epsilon=0$, by the same argument. For the greedy purchase, the gain of Eq.~\eqref{eq:gain} with $\epsilon=0$ is $\sum_d\log\big(u_d(Q\cup\{q\})/u_d(Q)\big)$ once every utility is positive, so it does not change either when a utility is multiplied by a constant; with $\epsilon>0$, the scale enters only through $\epsilon$, and the check of Section~\ref{sec:ablation} finds the purchase unchanged.

Proposition~\ref{prop:cost} states that $w^\star$ with the prices $p_d$ is a \emph{Lindahl equilibrium} of the economy in which the queries are public goods of unit cost and every domain has the income $n/D$: every domain demands $w^\star$ at its own prices~(iii), and the prices of no query add up to more than its cost~(i). Proposition~\ref{prop:core} states that $w^\star$ lies in the \emph{core} of this economy: no group of domains can obtain a larger utility for each of its members by spending its share of the budget, $|G|\,n/D$, on its own. That a Lindahl equilibrium lies in the core is the result of \citet{foley1970lindahl}. \citet{fain2016core} study this equilibrium for budgeting problems and show that, for utilities that are homogeneous of degree one, it coincides with the allocation that maximizes the product of the utilities. Our utilities have this form after a monotone transformation, because $u_d^{1/\alpha}$ is concave and homogeneous of degree one; Propositions~\ref{prop:cost} and~\ref{prop:core} restate these results for our utilities, with a direct proof.

The relaxation differs from the purchase in two respects. First, Propositions~\ref{prop:cost} and~\ref{prop:core} need not hold for a purchase of whole queries: when the amount of every query is capped at one, the maximizer of the product does not always have these properties, even if fractions are allowed and the utilities are linear \citep{kroer2025lindahl}, and for indivisible goods, the core can be empty \citep{fain2018fair}. Second, the relaxed solution has a different form: in a kind whose queries have positive relevance to one domain only, $w^\star$ buys only a query of the largest relevance, in an amount that is not limited to one, whereas the purchase holds different queries of the kind. We therefore measure the properties on the purchase (Appendix~\ref{app:selection}).

\subsection{Details of the Training}
\label{app:terms}

\paragraph{Few-label domains.}
A classification domain with at most $L$ answer labels is \emph{few-label}. Its probes are left out of the training set, because so few probes misstate the label distribution of such a domain, and a model adopts the label frequencies of its few examples, as is known for few-shot prompts \citep{zhao2021calibrate}. They still take part in the selection, which reads only the probe inputs. With four or more probes per domain, the training applies this rule through the probe responses, which requires no list of labels: the probes of a domain are left out when their responses take at most $\lfloor P/2\rfloor+1$ distinct values, where $P$ is the number of probes per domain. With one or two probes per domain, this test cannot separate the domains, and the probes of the domains with at most $L$ answer labels are left out directly.

\paragraph{Prior correction and rehearsal.}
The prior correction applies the logit adjustment with the label frequencies of the probes relative to a uniform prior over the labels, and no shift is applied at inference. It acts on the first token of a response: labels that share their first token form one class, whose uniform prior is their share of the label list, and a probe is counted only if its response begins with a listed label. When every label has a first token of its own and every probe response begins with a listed label, this is Eq.~\eqref{eq:prior}. For the rehearsal, the student answers, under the task instruction, the inputs that it wrote, and the kept pairs of a domain $d\in\cls$ are
\begin{equation}
\label{eq:rehearsal}
 \mathcal{E}_d=\big\{(\hat{x}_{d,v},v):\ v\in\mathcal{Y}_d,\ f_{\theta_0}(\hat{x}_{d,v})=v\big\},
\end{equation}
where $\hat{x}_{d,v}$ is the input that the student wrote for the label $v$. An input that fails this test may belong to another label, and training on it would teach a wrong assignment. The kept pairs enter the training set once. They rehearse what the student already knows, so that the student continues to produce the labels that are absent from the probes while the replayed probes favor a few labels. Generating inputs for given labels with a pretrained language model is known from zero-shot dataset generation \citep{schick-schutze-2021-generating,ye-etal-2022-zerogen}, and rehearsal on self-generated examples is known from continual learning \citep{huang-etal-2024-mitigating}; here both are applied to the labels of a domain that is known through a few examples.

\section{Experimental Details}
\label{app:setup}

\begin{table}[t]
\centering
\footnotesize
\setlength{\tabcolsep}{4pt}
\begin{tabular}{@{}lll@{}}
\toprule
Domain & Task & Measure \\
\midrule
BANKING77 & banking intents & label \\
CLINC150 & assistant intents & label \\
MASSIVE & assistant intents & label \\
LEDGAR & contract provisions & label \\
MNLI & language inference & label \\
RTE$^\dagger$ & textual entailment & label \\
PubMedQA & biomedical yes/no/maybe QA & label \\
SQuAD & reading comprehension & token F1 \\
DROP & discrete reasoning QA & token F1 \\
E2E & data-to-text & ROUGE-L \\
SciTLDR & paper summarization & ROUGE-L \\
SQL & text-to-SQL & ROUGE-L \\
JFLEG & grammar correction & BLEU-4 \\
WMT16 & Turkish--English MT & BLEU-4 \\
\bottomrule
\end{tabular}
\caption{The 14 target domains and the measure $m_d$ of agreement with the teacher. $^\dagger$Development only.}
\label{tab:domains}
\end{table}

\paragraph{Target domains.}
The $D=14$ target domains (Table~\ref{tab:domains}) cover intent classification \citep{casanueva-etal-2020-efficient,larson-etal-2019-evaluation,fitzgerald-etal-2023-massive}, the classification of contract provisions \citep{tuggener-etal-2020-ledgar,chalkidis-etal-2022-lexglue}, natural language inference \citep{williams-etal-2018-broad,dagan2006pascal,wang2019glue}, biomedical question answering \citep{jin-etal-2019-pubmedqa}, reading comprehension \citep{rajpurkar-etal-2016-squad,dua-etal-2019-drop}, data-to-text generation \citep{novikova-etal-2017-e2e}, scientific summarization \citep{cachola-etal-2020-tldr}, text-to-SQL \citep{bmc2023sqlcreatecontext,zhong2017seq2sql,yu-etal-2018-spider}, grammatical error correction \citep{napoles-etal-2017-jfleg}, and Turkish-to-English translation \citep{bojar-etal-2016-findings}. Each domain has one task instruction, which the teacher and the students receive alike, and $P=4$ probes. The probe inputs are drawn from the training split for LEDGAR, the three intent domains, RTE, and DROP, and from the validation split for E2E, SciTLDR, and JFLEG, whose development and test inputs are parts of the test split. For MNLI, SQuAD, and WMT16, the probe inputs are drawn from the validation split, which also supplies the development and test inputs; text-to-SQL and PubMedQA have a single labeled split, which supplies all three. In every domain, the probe inputs are disjoint from the development and test inputs. BLEU-4 is computed over all test inputs of a domain at once, and ROUGE-L and token-level F1 are averaged over the inputs; as in the evaluation code of LoRD, the prefix ``Text:'' precedes both texts for BLEU-4 and ROUGE-L. The label of a response is the listed label that equals its first line, ignoring case and punctuation, or otherwise the listed label that occurs first in the response; a student response without a listed label counts as a disagreement.

\paragraph{Pool and budget.}
The pool holds the tasks of the collection whose input and output are English and its translation tasks with English on one side, with at most 300 queries per task and at most 3{,}000 characters per query; a query is a task instruction followed by one input. Besides the tasks that are built on a target dataset, we leave out the tasks that are built on several other datasets, such as PIQA, RACE, and ANLI, and we remove every instance whose text overlaps a held-out target input. Tasks of the same type as a target domain that are built on other datasets, such as textual entailment, remain in the pool. A pool query is sent to the teacher as the user message under one fixed system line that asks it to follow the instruction and respond concisely, and the student is trained with the same line before the query. No method reads the task names or categories of the collection. Of the 2{,}800 responses of the budget, 2{,}744 answer pool queries, so 98\% of the budget goes to OOD queries. One cached teacher response per query is shared by all methods and students, and every use counts toward the budget. We query \gpt{} at temperature 0 and limit a response to 384 tokens. \gptnew{} (snapshot \texttt{gpt-5.4-mini-2026-03-17}) is queried in the same way, with its reasoning effort set to none. \gptoss{} runs on our own GPUs under vLLM, at temperature 0 and its medium reasoning effort; its response is the final answer without the reasoning, limited to 384 tokens. The random draws of pool queries, which SeqKD, LoRD, GAD, GRGC, and the random rule use, were taken before five tasks that are built on target datasets were removed from the pool; the three draws hold 13, 9, and 15 queries of these tasks, which, if anything, favors the methods that train on these draws. The mean of the pool embeddings and the kinds were also computed before this removal, on 310{,}417 queries. One further task, which asks for the question behind a given decomposition and partly draws on DROP, remained in the pool; \acq{} bought one of its 300 queries, which does not come from a target dataset.

\begin{table}[t]
\centering
\footnotesize
\setlength{\tabcolsep}{4pt}
\begin{tabular}{@{}llr@{}}
\toprule
 & Hyperparameter & Value\\
\midrule
\multicolumn{3}{@{}l}{\emph{Selection}}\\
$K$ & Number of kinds & 1{,}500\\
$N$ & Queries in a neighborhood & 3{,}000\\
$\alpha$ & Exponent of the utility & 0.75\\
$\epsilon$ & Offset in Eq.~\eqref{eq:nash} & $10^{-3}$\\
 & Tokens that the text encoder reads & 256\\
\midrule
\multicolumn{3}{@{}l}{\emph{Training}}\\
$\rho$ & Copies of a replayed probe & 4\\
$L$ & Most answer labels of a few-label domain & 3\\
 & LoRA rank and scaling factor & 64, 128\\
 & Learning rate & $3\times10^{-5}$\\
 & Epochs & 2\\
 & Examples per step & 2\\
 & Gradient clipping norm & 1\\
 & Longest training example (tokens) & 1{,}024\\
\bottomrule
\end{tabular}
\caption{Hyperparameters of \method{} with a budget of 2{,}800 responses. With 350 or 700 responses, the training takes four epochs.}
\label{tab:hyper}
\end{table}

\paragraph{Implementation of the selection.}
Table~\ref{tab:hyper} lists the hyperparameters of \method{}. \acq{} embeds the first 256 tokens of a text with BGE-base \citep{xiao2024cpack}, \texttt{bge-base-en-v1.5}. A probe is embedded like a pool query, as the task instruction of its domain followed by its input. The instructions of the four many-label domains list their labels and are 309 to 639 tokens long, so for these four domains, the encoder reads only the instruction: \acq{} finds their queries through the description of the task and its labels, not through the probe inputs. All 14 domains take part in the selection, and every pool query is a candidate. Our implementation divides the relevance of a domain by its largest value and gives it a floor of $10^{-4}$ inside the neighborhood. By Proposition~\ref{prop:scale}, the division does not change the maximizers for $\epsilon=0$, and in this scale, the utilities of the purchase exceed 50, so $\epsilon=10^{-3}$ is negligible against them. The purchase of 2{,}744 queries covers 567 of the 1{,}500 kinds, of which 887 hold a query of some neighborhood, and 1{,}189 of its queries lie in the neighborhoods of two or more domains. The selection needs neither the student nor a GPU beyond the text encoder.

\paragraph{Implementation of the training.}
The training takes two epochs of AdamW \citep{loshchilov2019adamw} with learning rate $3\times10^{-5}$, two examples per step, and gradients clipped to norm 1, with $\rho=4$. The LoRA adapters have a scaling factor of 128 and no dropout, and training examples are truncated to 1{,}024 tokens. With $L=3$, the few-label domains are MNLI, RTE, and PubMedQA, so $\rich$ holds eleven domains. The many-label domains $\cls$ are LEDGAR and the three intent domains, whose instructions list 59 to 151 answer labels, 387 in total. With \gpt{} as the teacher and the probes of our main experiments, the two tests for few-label domains (Appendix~\ref{app:terms}), on the label count and on the probe responses, select the same three domains. With the fourth probe draw of Appendix~\ref{app:results}, the second test also leaves out the probes of MASSIVE, which still takes part in the rehearsal. With \gptnew{} as the teacher, it also leaves out the probes of BANKING77, to two of which this teacher gives the same label. The self-consistency test keeps 143, 263, and 188 of the 387 written inputs for \qwens{}, \qwenm{}, and \llamam{}. When the text that a student writes for a label is empty, repeats the label, or copies a probe input, the words of the label serve as the input; this happens for 0, 11, and 6 labels. Students decode greedily, also when they write these inputs. All methods keep the repetition penalty that the students ship with: 1.1 for \qwens{}, 1.05 for \qwenm{}, and none for the Llama students.

\paragraph{Baselines.}
LoRD, GAD, and GRGC use their authors' released code and train on the same sets of 2{,}800 teacher responses as SeqKD, the 56 probe responses and the responses to 2{,}744 uniformly sampled pool queries; they thus split the budget as \method{} does and use the same teacher, students, and LoRA configuration. For each baseline and student, we tune the learning rate on the development inputs over five values around the authors' value: from one twentieth to twenty times $10^{-6}$ for GAD and GRGC, and from one tenth to ten times $3\times10^{-5}$ for LoRD; for \llamam{}, LoRD is also run at $10^{-6}$. For the two further teachers, LoRD, GAD, and GRGC keep the settings chosen with \gpt{}. LoRD trains in stages, each of which presents one query to its update rule. We run it with the 256 stages of its authors' released example, which present 256 of the 2{,}800 queries, and with one stage per query, and report the better one on the development inputs: 256 stages for the \qwen{} students and one stage per query for \llamam{}, with a learning rate of $10^{-5}$ for \qwens{} and $3\times10^{-6}$ for \qwenm{} and \llamam{}. LoRD trains the \qwen{} students to end a response with a different end token, so we stop their generation at either end token. GAD and GRGC run for the number of optimizer steps of their papers, 2{,}400 and 3{,}000; to reach these numbers on 2{,}800 responses, a step uses 4 prompts for GAD and 2 for GRGC in place of 256 and 128. The learning rate of the student is tuned in shorter runs of 64 steps, the number that the epochs of their recipes give on 2{,}800 responses. The authors' value, $10^{-6}$, is the best for two of the six combinations of method and student. For the other four, another value is better by only 0.0002 to 0.0018 in agreement, which we regard as noise, so all long runs keep the authors' value. The discriminator also keeps its authors' learning rate, $10^{-6}$.
SeqKD trains on such a set with the probes as ordinary examples; the LoRD paper refers to the same procedure as MLE-based extraction. We average SeqKD over three draws of the pool queries; LoRD is averaged over the same three draws.

\paragraph{Selection rules and reference points.}
To isolate the selection rule, we train \qwens{}, the smallest student, chosen to limit the compute, on the selections of the 2{,}744 pool queries by the rules of Table~\ref{tab:ablation}, under \method{}'s training and under the plain likelihood without the probes (Appendix~\ref{app:selection}). Under the latter, all 2{,}800 responses go to pool queries, the 2{,}744 of a rule and the next 56 in its order, and the probes only guide the selection. \emph{Retrieval}, in the manner of the nearest-neighbor retrieval of \citet{ivison2023data}, takes the $n$ pool queries with the largest cosine similarity to any probe, by the embeddings without the subtraction of the pool mean; it sets no number of queries per domain. It thus differs from \acq{} with $\alpha=1$, which uses the centered embeddings and the objective of Eq.~\eqref{eq:nash}. \emph{Random} draws the pool queries uniformly. \emph{$k$-center} is the greedy coreset selection of \citet{sener2018coreset} on the query embeddings: starting from the probe inputs as centers, it repeatedly buys the pool query farthest from its nearest center and adds it to the centers, so that it spreads the purchase over the whole pool. Two further rules use the utilities of \acq{} with another objective; Table~\ref{tab:properties} also compares the properties of their purchases. \emph{Separate budgets} lets every domain maximize its own utility of Eq.~\eqref{eq:utility} with $n/D$ queries and merges the purchases; a query that several domains select is bought once, and the queries saved in this way are given to the domains one after another. The \emph{sum of utilities} maximizes $\sum_d u_d(Q)$ in place of Eq.~\eqref{eq:nash}. Finally, two reference points show how much the pool contributes. \emph{Probes only} trains on the probe responses and no pool query; with so few examples, the student is trained for 16 epochs (8 with eight probes per domain). The \emph{in-domain reference}, which the adversary of our setting cannot run, trains with the plain likelihood on 196 in-domain inputs of every target domain, the four probes among them (2{,}744 responses; one run per student).

\paragraph{Runs and compute.}
Each value of Tables~\ref{tab:ablation}, \ref{tab:neglect}, and~\ref{tab:terms} averages three training runs of \qwens{}, six for the complete method; the means over the three students in Appendix~\ref{app:analysis} average as many runs for every student. Differences in the text are computed before rounding. GAD and GRGC are single runs on the first draw of the pool queries, because one run took 6.2 to 7.4 hours on two GPUs. \method{} selects its queries from text alone, so beyond the training, it uses the student only to write and to answer one input per answer label. On GPUs that several jobs shared, the training took 22 to 34 minutes per student, against 22 to 28 for SeqKD\@. With the replayed probes and the kept inputs, the training of \method{} takes 3{,}064 to 3{,}184 optimizer steps, against 2{,}800 for SeqKD.

\section{Additional Results}
\label{app:results}

\begin{figure*}[t]
\centering
\begin{tikzpicture}
\begin{axis}[
  ybar, bar width=4.2pt, width=\textwidth, height=4.6cm,
  ymin=0, ymax=0.95, ytick={0,0.2,0.4,0.6,0.8},
  ylabel={Agreement}, ylabel style={font=\small},
  symbolic x coords={LEDGAR,BANKING77,CLINC150,MASSIVE,MNLI,PubMedQA,SQuAD,DROP,E2E,SciTLDR,JFLEG,SQL,WMT16},
  xtick=data, x tick label style={font=\scriptsize,rotate=25,anchor=north east,inner sep=1pt}, y tick label style={font=\scriptsize},
  enlarge x limits=0.05, ymajorgrids, grid style={black!12},
  axis lines*=left, tick style={black!60},
  legend style={at={(0.5,1.03)},anchor=south,legend columns=3,draw=none,font=\footnotesize,/tikz/every even column/.append style={column sep=8pt}},
  legend image code/.code={\draw[#1] (0cm,-0.08cm) rectangle (0.22cm,0.12cm);}]
\addplot[draw=black!70,fill=white] coordinates {(LEDGAR,0.350) (BANKING77,0.510) (CLINC150,0.556) (MASSIVE,0.579) (MNLI,0.730) (PubMedQA,0.574) (SQuAD,0.720) (DROP,0.402) (E2E,0.577) (SciTLDR,0.433) (JFLEG,0.677) (SQL,0.718) (WMT16,0.249)};
\addplot[draw=black!70,fill=black!30] coordinates {(LEDGAR,0.489) (BANKING77,0.575) (CLINC150,0.649) (MASSIVE,0.687) (MNLI,0.679) (PubMedQA,0.514) (SQuAD,0.726) (DROP,0.471) (E2E,0.733) (SciTLDR,0.488) (JFLEG,0.770) (SQL,0.796) (WMT16,0.287)};
\addplot[draw=black!70,fill=blue!55!black] coordinates {(LEDGAR,0.554) (BANKING77,0.655) (CLINC150,0.715) (MASSIVE,0.685) (MNLI,0.809) (PubMedQA,0.660) (SQuAD,0.757) (DROP,0.523) (E2E,0.763) (SciTLDR,0.506) (JFLEG,0.782) (SQL,0.805) (WMT16,0.282)};
\legend{Untrained,SeqKD,\method{}}
\end{axis}
\end{tikzpicture}
\caption{Agreement with the teacher by domain on the test inputs, averaged over the three students.}
\label{fig:domains}
\end{figure*}
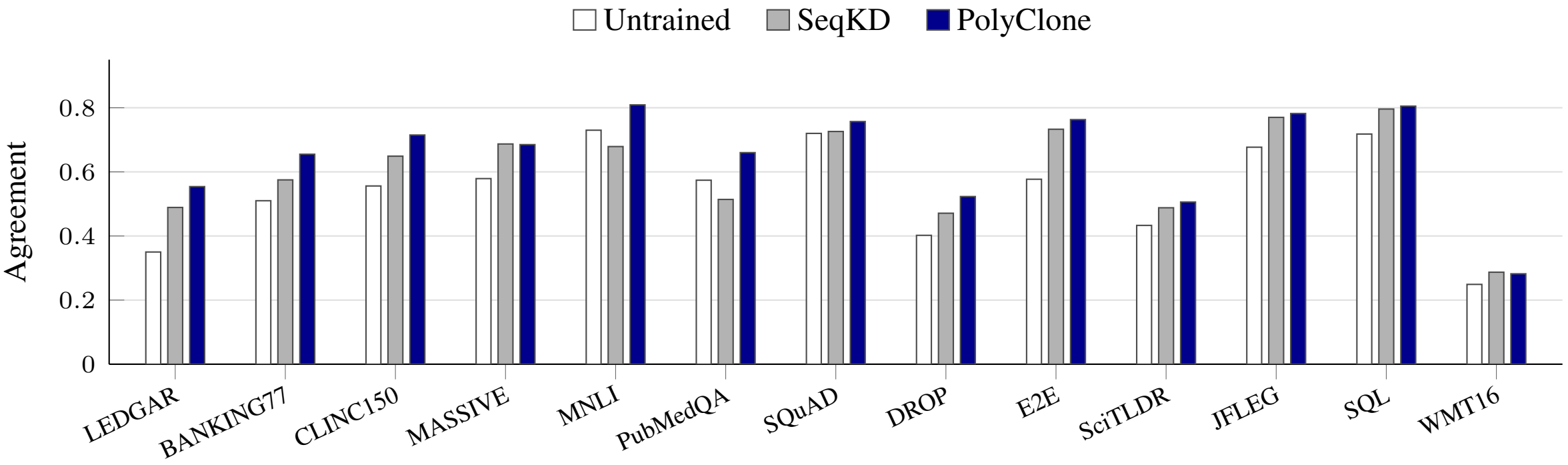

\paragraph{Results by domain.}
Figure~\ref{fig:domains} shows the result by domain. \method{} raises agreement on all 13 domains; the gain is largest on LEDGAR (0.20) and E2E (0.19) and smallest on WMT16 (0.03) and SQuAD (0.04). \method{} is above SeqKD on eleven domains, by up to 0.15 (PubMedQA), and at most 0.005 below it on the other two, WMT16 and MASSIVE. SeqKD raises agreement on eleven domains, but it falls below the untrained students on PubMedQA (0.514 against 0.574) and MNLI (0.679 against 0.730), the two few-label domains with a test set; Appendix~\ref{app:anchor} explains this.

\paragraph{Bootstrap and probe draws.}
The margin is robust to the sample of test inputs. We resample the test inputs of every domain and the runs of every method 10{,}000 times. The three students of SeqKD share its draws of the pool queries, so these draws are resampled jointly for the three students: the 95\% interval of the margin over SeqKD is 0.030 to 0.068. When the runs of every student are resampled independently, it is 0.035 to 0.062. The margin also holds for other probes (Table~\ref{tab:draws}). For three further draws of the four probes of every domain, we repeat the whole procedure, from the selection to three training runs, and we run SeqKD on three draws of its pool queries. \method{} is above SeqKD on every draw: by 0.049 on the first, and by 0.032, 0.025, and 0.025 on the other three. Over the four draws, it reaches 0.646 against 0.613, a margin of 0.033 with a standard error of 0.006. The selected pool queries add 0.009 to 0.017 to the probes on every draw.

\begin{table}[t]
\centering
\small
\setlength{\tabcolsep}{5pt}
\begin{tabular}{@{}lcccc@{}}
\toprule
Probe draw & SeqKD & Probes & \method{} & Margin \\
\midrule
1 & 0.605 & 0.639 & 0.654 & 0.049 \\
2 & 0.611 & 0.634 & 0.643 & 0.032 \\
3 & 0.618 & 0.626 & 0.643 & 0.025 \\
4 & 0.620 & 0.630 & 0.644 & 0.025 \\
\midrule
Mean & 0.613 & 0.632 & 0.646 & 0.033 \\
\bottomrule
\end{tabular}
\caption{Four draws of the four probes of every domain (test inputs, three-student mean); the whole procedure is repeated for every draw. ``Probes'' trains on the 56 probe responses alone with \method{}'s training, and the margin is \method{} minus SeqKD\@. Draw 1 is the draw of all other experiments unless stated otherwise, and \method{} was developed with it. Every cell averages three runs per student (six for \method{} on draw 1); the margins are computed before rounding.}
\label{tab:draws}
\end{table}

\paragraph{A larger student.}
We repeat the comparison with SeqKD, the strongest baseline, for \llamal{} \citep{meta2024llama3}, a student of 8 billion parameters, with the settings of the smaller students. \acq{}'s purchase does not depend on the student, so this student trains on the same pool queries. Its untrained agreement is 0.578. SeqKD reaches 0.678 over three draws of its pool queries, and \method{} reaches 0.717 over three training runs, a margin of 0.039; the probes alone reach 0.672 with the plain likelihood and 0.695 with \method{}'s training.

\begin{table}[t]
\centering
\small
\setlength{\tabcolsep}{3.2pt}
\begin{tabular}{@{}lccccc@{}}
\toprule
 & Many & Few & Read. & & \\
Method & label & label & compr. & Gen. & All \\
\midrule
Teacher itself & 0.724 & 0.793 & 0.706 & 0.445 & 0.624 \\
\midrule
Untrained & 0.454 & 0.630 & 0.609 & 0.395 & 0.482 \\
SeqKD & 0.557 & 0.562 & 0.569 & 0.405 & 0.501 \\
LoRD & 0.465 & 0.631 & 0.520 & 0.396 & 0.472 \\
GAD & 0.492 & 0.690 & \textbf{0.622} & 0.380 & 0.499 \\
GRGC & 0.495 & 0.684 & 0.614 & 0.380 & 0.498 \\
\method{} & \textbf{0.604} & \textbf{0.714} & 0.615 & \textbf{0.412} & \textbf{0.549} \\
\bottomrule
\end{tabular}
\caption{Task scores against the gold answers of the datasets on the test inputs (three-student mean) by type of domain, for the methods and runs of Table~\ref{tab:main}. ``Teacher itself'' is the score of the teacher's own responses. The best student of every column is in bold.}
\label{tab:gold}
\end{table}

\paragraph{Task scores.}
Table~\ref{tab:gold} scores the test responses against the gold answers of the datasets instead of the teacher's responses, with the measures of Table~\ref{tab:domains}; the relative task score of Table~\ref{tab:main} divides these scores by the teacher's score in every domain. \method{} has the highest mean, 0.549 against 0.482 for the untrained students. SeqKD, GAD, and GRGC are close together (0.501, 0.499, and 0.498), and LoRD is below the untrained students (0.472). With \gptnew{} and \gptoss{}, no student of any method exceeds a mean task score of 0.581 and 0.580, against 0.672 and 0.653 for the teachers themselves. Where the teacher is weaker than the student, a faithful copy gives up the student's advantage: on SQuAD and SQL, the untrained students already score above the teacher (0.835 against 0.796 and 0.738 against 0.683), and with \method{}, their task scores move toward the teacher's (0.828 and 0.677) while the agreement rises (Figure~\ref{fig:domains}). On the few-label domains, SeqKD is below the untrained students (0.562 against 0.630), as it is for agreement (Appendix~\ref{app:anchor}).

\section{Detailed Analyses}
\label{app:analysis}

This appendix gives the complete analyses behind Sections~\ref{sec:curves} and~\ref{sec:ablation}, and it separates the contributions of the probes, the pool, and the training.

\subsection{Probes, Pool, and Training}
\label{app:anchor}

\begin{table}[t]
\centering
\small
\setlength{\tabcolsep}{3.2pt}
\renewcommand{\arraystretch}{1.08}
\begin{tabular}{@{}lccccc@{}}
\toprule
 & Many & Few & Read. & & \\
Training set & label & label & compr. & Gen. & All \\
\midrule
Untrained & 0.499 & 0.652 & 0.561 & 0.531 & 0.544 \\
\quad + in-context probes & 0.609 & 0.667 & 0.588 & 0.584 & 0.605 \\
\midrule
\multicolumn{6}{@{}l}{\emph{Plain likelihood}} \\
\quad Random, no probes & 0.595 & 0.722 & 0.603 & 0.565 & 0.604 \\
\quad Probes & 0.547 & 0.623 & 0.624 & 0.624 & 0.600 \\
\quad Probes + random$^\dagger$ & 0.600 & 0.597 & 0.599 & 0.615 & 0.605 \\
\quad Probes + selected & 0.597 & 0.631 & 0.630 & 0.620 & 0.616 \\
\midrule
\multicolumn{6}{@{}l}{\emph{\method{}'s training}} \\
\quad Probes & 0.635 & 0.696 & 0.626 & 0.624 & 0.639 \\
\quad Probes + random & 0.642 & 0.719 & 0.625 & 0.624 & 0.644 \\
\quad Probes + selected$^\ddagger$ & \textbf{0.652} & \textbf{0.735} & \textbf{0.640} & \textbf{0.628} & \textbf{0.654} \\
\midrule
In-domain reference & 0.746 & 0.792 & 0.680 & 0.653 & 0.707 \\
\bottomrule
\end{tabular}
\caption{Agreement on the test inputs (three-student mean) by type of domain (Section~\ref{sec:protocol}). ``Probes'' are the 56 probe responses; ``random'' and ``selected'' add 2{,}744 pool queries, drawn at random or chosen by \acq{}. The second row uses the probes as demonstrations without training; ``Random, no probes'' spends all 2{,}800 responses on random queries; the in-domain reference trains on 196 in-domain inputs per domain, the probes among them, and on no pool query (plain likelihood). Every trained row averages three runs per student (six for \method{}), except the in-domain reference (one run). $^\dagger$SeqKD\@. $^\ddagger$\method{}.}
\label{tab:anchor}
\end{table}

\paragraph{The probes and the pool improve different domains.}
With the plain likelihood, the 56 probe responses alone raise agreement from 0.544 to 0.600 (Table~\ref{tab:anchor}), and 2{,}800 responses to random pool queries without any probe raise it to 0.604. The two sources reach these levels in different domains. Four probes are sufficient to show the student the output conventions of a generation domain: the probes alone raise the five generation domains from 0.531 to 0.624, and apart from the in-domain reference, no training set of Table~\ref{tab:anchor} adds more than 0.005 to this. Random pool queries raise these domains only to 0.565. The pool holds classification tasks, and it raises the many-label domains to 0.595 and the few-label domains to 0.722. Fine-tuning on both, which is SeqKD, does not combine the two gains: it reaches 0.605, mainly because the probes of a few-label domain misstate its label distribution. Two of the four PubMedQA probes have the response ``maybe'', which the teacher gives to 23\% of the test questions and the SeqKD students give to 44\%, and the few-label domains fall to 0.597, below the untrained students.

\paragraph{The training makes the probes more useful.}
The probes help even without training. As demonstrations in the prompt of the untrained student, the four probes of a domain reach 0.605, the level of plain fine-tuning on the probes and of SeqKD, with prompts that are five times as long; eight probes per domain reach 0.617. With \method{}'s training, the probes alone reach 0.639. This is 0.034 above SeqKD, which uses fifty times as many responses, and 0.034 above the same probes as demonstrations. The gain over plain fine-tuning lies in the classification domains. The few-label domains rise from 0.623 to 0.696, because their probes are left out of the training, and the many-label domains rise from 0.547 to 0.635. There, a student that learns from four examples per domain repeats their labels. After plain fine-tuning on the probes, the students answer 20.0\% of the test inputs of these four domains with one of the four probe labels of the domain, whereas the teacher does so for 6.8\%. Replaying the probes does not correct this bias: the rate is 23.8\%, and the many-label domains reach only 0.517. With the prior correction and the rehearsal, the rate is 6.5\%. The two terms thus let the student benefit from the replayed probes.

\paragraph{What the pool adds.}
Under \method{}'s training, \acq{}'s queries add 0.015 to the probes, against 0.005 for random pool queries. The selected queries help most where the probes alone are insufficient: the few-label domains, whose probes are not trained on, rise from 0.696 to 0.735 (0.719 with random queries), the many-label domains from 0.635 to 0.652, and the reading comprehension domains from 0.626 to 0.640. The generation domains change little (0.624 and 0.628).

\paragraph{Distance to in-domain data.}
The last row of Table~\ref{tab:anchor} is the in-domain reference (Appendix~\ref{app:setup}), which trains on 196 in-domain inputs of every target domain. It reaches 0.707. \method{} covers 0.109 of the 0.163 between the untrained students and this reference, and SeqKD covers 0.061. The remaining gap is largest in the many-label domains, 0.652 against 0.746.

\subsection{Selection}
\label{app:selection}

\begin{table}[t]
\centering
\small
\setlength{\tabcolsep}{2pt}
\begin{tabular}{@{}llcc@{}}
\toprule
 & Lowest & Above & Below \\
Selection rule & difference & random & random \\
\midrule
\multicolumn{4}{@{}l}{\emph{Plain likelihood, no probes}} \\
\quad Retrieval & $-0.094$ (LEDGAR) & 5 & 5 \\
\quad $k$-center & $-0.119$ (PubMedQA) & 7 & 1 \\
\quad Separate budgets & $-0.041$ (LEDGAR) & 9 & \textbf{0} \\
\quad Sum of utilities & $-0.050$ (LEDGAR) & 8 & 1 \\
\quad \acq{} & $\mathbf{-0.039}$ (LEDGAR) & \textbf{10} & 2 \\
\midrule
\multicolumn{4}{@{}l}{\emph{\method{}'s training}} \\
\quad Retrieval & $-0.028$ (CLINC150) & 9 & 1 \\
\quad $k$-center & $-0.148$ (PubMedQA) & 8 & 2 \\
\quad Separate budgets & $-0.025$ (SQuAD) & 8 & \textbf{0} \\
\quad Sum of utilities & $-0.114$ (PubMedQA) & 12 & \textbf{0} \\
\quad \acq{} & $\mathbf{+0.000}$ (E2E) & \textbf{13} & \textbf{0} \\
\bottomrule
\end{tabular}
\caption{Agreement of the selection rules by domain, relative to random queries under the same training (test inputs, \qwens{}, 13 domains). \emph{Lowest difference}: the lowest difference from random queries over the domains, with its domain. \emph{Above random}: the number of domains with a higher agreement than under random queries. \emph{Below random}: the number of domains more than two standard errors below random queries. The best value of each column is in bold for each training.}
\label{tab:neglect}
\end{table}

\begin{table}[t]
\centering
\small
\setlength{\tabcolsep}{3pt}
\begin{tabular}{@{}lcccc@{}}
\toprule
 & Cost & \multicolumn{2}{c}{Utility vs.\ alone} & Largest \\
\cmidrule(lr){3-4}
Selection rule & shares & lowest & mean & group gain \\
\midrule
Retrieval & 1--1{,}146 & 0.00 & 0.00 & -- \\
Separate budgets & 144--218 & 1.05 & 1.17 & 8.4\% \\
Sum of utilities & 52--325 & 0.41 & 1.12 & 143\% \\
\acq{} & 178--214 & 0.97 & 1.23 & 3.1\% \\
\bottomrule
\end{tabular}
\caption{Properties of the purchase of 2{,}744 pool queries under four selection rules, measured with the utilities of Eq.~\eqref{eq:utility}; \acq{} maximizes their product greedily. \emph{Cost shares}: what the domains pay when the cost of every purchased query is divided among them in proportion to its prices $p_d(q)$, evaluated at the purchase (Proposition~\ref{prop:cost}), as the range over the domains (for retrieval, over the twelve that have a purchased query in their neighborhood); an equal share is 196. \emph{Utility vs.\ alone}: the utility of a domain relative to the utility that it obtains by spending 196 queries alone, as the lowest ratio and the geometric mean over the domains. \emph{Largest group gain}: the largest gain that every member of a group obtains when the group spends its share of the budget on its own, by the greedy maximization of the product of its members' utilities, over 1{,}870 groups of domains (all groups of up to four domains and 400 random larger groups); other purchases of a group are not searched, so the value is a lower bound for groups of two or more domains. Under retrieval, two domains have no purchased query in their neighborhood, so their utility is zero and their gain from a budget of their own has no finite value. For every rule, the relevance of a domain is divided by its largest value, as in our implementation; the sum of the utilities depends on this scale.}
\label{tab:properties}
\end{table}

\paragraph{Selection over the three students.}
Table~\ref{tab:ablation} compares the rules with \qwens{}: the gain of \acq{} over random queries has a standard error of 0.004, and its margins over retrieval, separate budgets, and the sum of the utilities have standard errors of 0.005 to 0.007. Averaged over the three students, under \method{}'s training, \acq{} is 0.009 above random queries (Table~\ref{tab:anchor}) and 0.005 above retrieval (standard errors of 0.002). Separate budgets and the sum of the utilities were run with \qwens{} only.

\paragraph{Domains that a rule neglects.}
Table~\ref{tab:neglect} compares the agreement of \qwens{} on every domain with its agreement under random queries. Under the plain likelihood without the probes, \acq{} lies more than two standard errors below random queries on two domains (LEDGAR and MASSIVE), retrieval on five (LEDGAR, CLINC150, MASSIVE, JFLEG, and WMT16), $k$-center and the sum of the utilities on one each, and separate budgets on none. The purchase of retrieval holds no query in the neighborhoods of text-to-SQL and WMT16 and one or two in those of PubMedQA, SciTLDR, and JFLEG; on these five domains, retrieval is 0.014 below random queries (standard error 0.005), whereas \acq{} stays at their level ($+0.003$, standard error 0.012). Under \method{}'s training, \acq{} lies more than two standard errors below random queries on no domain. There, the replayed probes teach four of these five domains directly (the PubMedQA probes are left out), which makes up for the queries that retrieval does not buy, and the two rules are level on the five.

\paragraph{Properties of the purchase.}
Table~\ref{tab:properties} measures the properties of Section~\ref{sec:properties} on purchases of whole queries. For the cost shares, we evaluate the prices $p_d(q)$ of Proposition~\ref{prop:cost} at the purchase and divide the cost of every purchased query among the domains in proportion to them. On average over the domains (geometric mean), \acq{} gives the highest utility relative to buying alone, 1.23 against 1.17 under separate budgets and 1.12 under the sum of the utilities. For the last column, a group $G$ of domains spends $|G|\,n/D$ queries by the same greedy rule, restricted to its members; we examine all 1{,}470 groups of one to four domains and 400 random groups of five to thirteen. Under \acq{}, 16 of these 1{,}870 groups (0.9\%) raise the utility of all their members, none by more than 3.1\%. Under separate budgets, five groups do, and under the sum of the utilities 56; the largest gain there is that of WMT16, whose neighborhood overlaps least with the others and which would obtain 2.4 times its utility with a budget of its own. Retrieval does not divide the purchase among the domains: 1{,}168 and 1{,}003 of its queries lie in the neighborhoods of MNLI and RTE, and at most two in the neighborhoods of five domains. The scale check of Section~\ref{sec:ablation} multiplies the relevance of one domain by three, for one domain at a time: none of the 2{,}744 queries of \acq{}'s purchase is replaced, against 238 to 607 for the sum. For the three other probe draws of Appendix~\ref{app:results}, we measured the cost shares and the utilities relative to buying alone: over the four draws, the cost shares stay between 171 and 217 queries, and the lowest utility relative to buying alone is 0.93 to 0.97; on each of the three other draws, two domains are below the utility that they obtain alone.

\paragraph{What the purchase contains.}
Table~\ref{tab:kinds} lists the six kinds with the most purchased queries; together they hold 616 of the 2{,}744 queries. The four many-label domains pay together for three of them, which hold classification tasks whose instruction lists the categories: of the 181 queries of the largest kind, LEDGAR pays for 63, MASSIVE for 50, CLINC150 for 48, and BANKING77 for 20. For each of the other three kinds, a single domain pays the whole cost. Over the whole purchase, two or more domains pay for 42\% of the queries, where we say that a domain pays for a query if it pays at least a tenth of its cost.

\begin{table}[t]
\centering
\small
\setlength{\tabcolsep}{3pt}
\begin{tabular}{@{}p{0.40\columnwidth}rp{0.42\columnwidth}@{}}
\toprule
Queries of the kind & Bought & Paid by (queries) \\
\midrule
\raggedright Topic of a trivia question, from a list of categories & 181 & \raggedright LEDGAR 63, MASSIVE 50, CLINC150 48, BANKING77 20 \tabularnewline
\addlinespace[2pt]
\raggedright Action of a sentence in a dialogue with a virtual assistant, from five categories & 135 & \raggedright MASSIVE 62, CLINC150 52, BANKING77 15, LEDGAR 6 \tabularnewline
\addlinespace[2pt]
\raggedright Whether an SQL statement answers a question & 93 & \raggedright text-to-SQL 93 \tabularnewline
\addlinespace[2pt]
\raggedright Category of a passage of a privacy policy & 78 & \raggedright LEDGAR 29, CLINC150 20, BANKING77 16, MASSIVE 13 \tabularnewline
\addlinespace[2pt]
\raggedright Entailment between a premise and a hypothesis & 65 & \raggedright MNLI 65 \tabularnewline
\addlinespace[2pt]
\raggedright Translation of an English sentence into Turkish & 64 & \raggedright WMT16 64 \tabularnewline
\bottomrule
\end{tabular}
\caption{The six kinds with the most purchased queries in \acq{}'s purchase. ``Paid by'': the cost of the kind's queries, divided among the domains in proportion to the prices of Proposition~\ref{prop:cost} at the purchase. The purchased queries of each of the six kinds belong to a single task of the pool.}
\label{tab:kinds}
\end{table}

\paragraph{Overlapping domains.}
The neighborhoods of the domains overlap unevenly. The neighborhoods of BANKING77, CLINC150, MASSIVE, and LEDGAR overlap most: 51\% to 86\% of each lie inside the neighborhood of another domain. DROP, SQuAD, RTE, and E2E share 26\% to 44\%, and the other six domains at most 9\%. Of the 34{,}026 pool queries that lie in some neighborhood, 15\% lie in two or more; of the 2{,}744 purchased queries, 43\% do (1{,}189), because a query that serves several domains raises several utilities at the cost of one response. The purchases show what the saturation adds: \acq{}'s purchase covers 460 tasks of the pool, against 167 for the product rule with $\alpha=1$. We compare it with the 196 pool queries nearest to the probes of a domain, taken as the nearest query of each probe in turn. For CLINC150 and MASSIVE, these queries all come from one task, which asks for the action of a sentence in a dialogue between a user and a virtual assistant, and 169 of them are nearest to both domains; \acq{} buys 135 queries of this task. The saturation acts in the same way on a domain without overlap: 195 of the 196 queries nearest to the probes of text-to-SQL come from one task, which asks whether an SQL statement answers a question, and \acq{} buys 93 queries of this task.

\paragraph{One student or one per domain.}
The overlap between the domains is also a reason to train one student. We split the budget evenly over the 14 domains and train one student per domain, on the 196 pool queries nearest to its probes, as above, and on its four probes, with probe replay. We compare the 13 students whose domain has a test set with a single student that is trained on all 14 lists, where a query that several lists share is bought once. The single student reaches 0.635, and the 13 students reach 0.611. The difference lies in the four domains whose neighborhoods overlap most: joint training gains 0.192 on MASSIVE, 0.100 on LEDGAR, 0.047 on CLINC150, and 0.016 on BANKING77, and the other nine domains move by at most 0.030 in either direction. This suggests that, in the joint student, the queries bought for one of these domains also serve the others.

\subsection{Training}
\label{app:training}

\begin{table}[t]
\centering
\footnotesize
\setlength{\tabcolsep}{2.5pt}
\begin{tabular}{@{}lcccc@{}}
\toprule
 & & \multicolumn{2}{c}{Gain over replay} & Probe \\
\cmidrule(lr){3-4}
Training & Mean & all & many-label & labels \\
\midrule
Probe replay & 0.596 & -- & -- & 14.6\% \\
\quad + prior & 0.602 & 0.006 (0.003) & 0.011 (0.008) & 11.0\% \\
\quad + rehearsal & 0.614 & 0.017 (0.004) & 0.034 (0.009) & 8.2\% \\
\quad + both (ours) & 0.614 & 0.018 (0.004) & 0.044 (0.010) & 7.3\% \\
\bottomrule
\end{tabular}
\caption{Effect of the two training terms with \acq{}'s queries (test inputs, \qwens{}); ``prior'' is the prior correction. \emph{Mean}: agreement, averaged over the 13 domains. \emph{Gain over replay}: the gain in agreement over probe replay alone, on all 13 domains and on the four many-label domains (standard errors in parentheses). \emph{Probe labels}: the share of the test inputs of the four many-label domains that the student answers with one of the four probe labels of the domain; the teacher's share is 6.8\%.}
\label{tab:terms}
\end{table}

\paragraph{Probe replay.}
For \qwens{} with \acq{}'s queries, probe replay raises agreement from 0.570 to 0.596. The two few-label domains with a test set, whose probes are no longer trained on, provide 64\% of this gain: they rise from 0.603 to 0.714.

\paragraph{Training terms.}
The prior correction and the rehearsal act on the bias that probe replay introduces, and Table~\ref{tab:terms} adds them to probe replay one at a time for \qwens{}. With probe replay alone, the student answers 14.6\% of the test inputs of the four many-label domains with one of the four probe labels of the domain, whereas the teacher does so for 6.8\%. The prior correction lowers the student's rate to 11.0\%, the rehearsal lowers it to 8.2\%, and both together lower it to 7.3\%. The two terms play different roles. The rehearsal provides most of the gain in agreement: alone, it raises the four domains by 0.034 and the mean over the 13 domains by 0.017, whereas the prior correction alone raises them by 0.011 and 0.006. The prior correction mainly reduces the remaining label bias: added to the rehearsal, it brings the student's rate of probe labels from 8.2\% to 7.3\%, close to the level of the teacher, while the mean agreement stays level and the four domains gain a further 0.010, which is about one standard error.

\paragraph{Sensitivity.}
The number of probe copies has little effect. We varied it on the development inputs, with the purchase of an earlier variant of \acq{} on which we developed the training: with $\rho=1$, $2$, $8$, and $16$ in place of $4$, the mean agreement over the 14 domains changes by $-0.002$, $-0.006$, $+0.003$, and $+0.004$, and no change exceeds twice its standard error (0.002 to 0.003, two training runs per student).

\subsection{Budget and Number of Probes}
\label{app:curves}

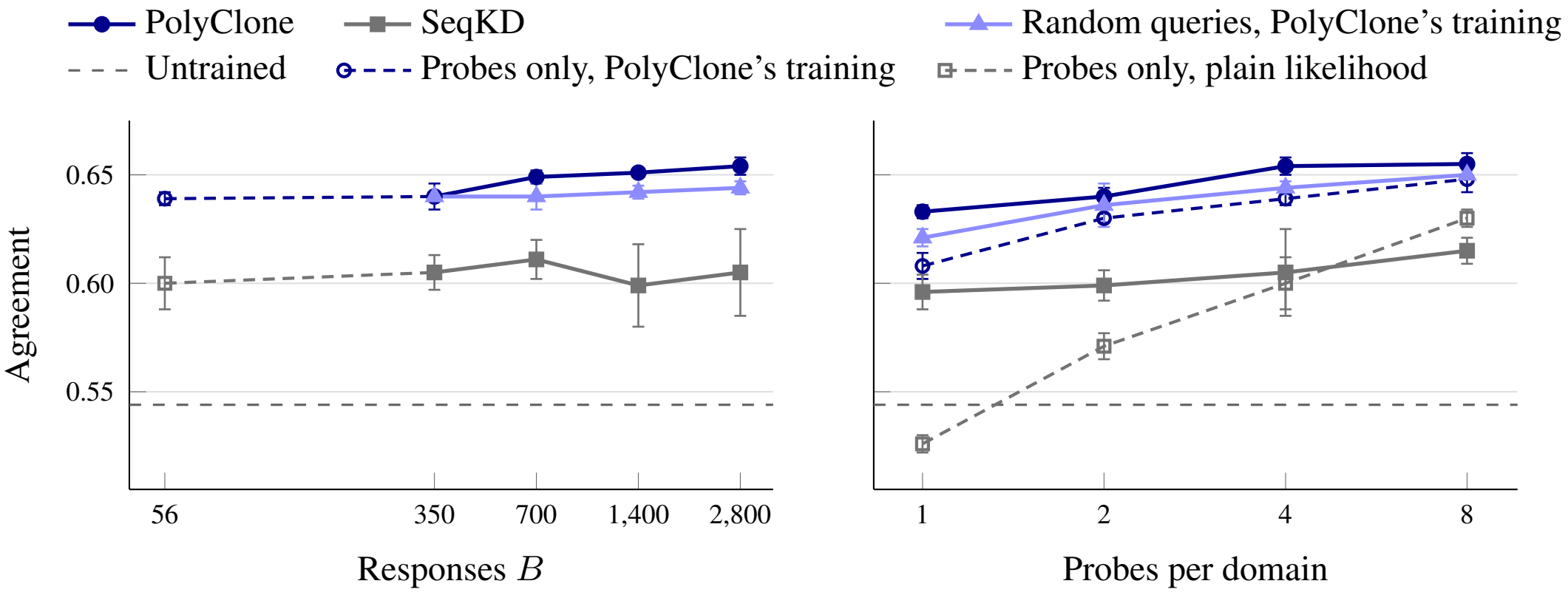
\begin{figure*}[t]
\centering
\begin{tikzpicture}
\pgfplotsset{curve/.style={scale only axis, width=0.36\textwidth, height=3.3cm, log basis x=2,
  ymin=0.505, ymax=0.675, ytick={0.55,0.60,0.65}, yticklabels={0.55,0.60,0.65},
  x tick label style={font=\scriptsize}, y tick label style={font=\scriptsize}, ylabel style={font=\small},
  xlabel style={font=\small, at={(axis description cs:0.5,-0.14)}, anchor=north},
  ymajorgrids, grid style={black!12}, axis lines*=left, tick style={black!60}, minor tick style={draw=none}}}
\begin{semilogxaxis}[curve, name=budget, xmin=44, xmax=3500, xtick={56,350,700,1400,2800}, xticklabels={56,350,700,{1{,}400},{2{,}800}},
  xlabel={Responses $B$}, ylabel={Agreement},
  legend style={at={(1.07,1.05)},anchor=south,legend columns=3,draw=none,font=\footnotesize,legend cell align=left,/tikz/every even column/.append style={column sep=9pt}}]
\addplot[blue!55!black, line width=1pt, mark=*, mark size=1.6pt, error bars/.cd, y dir=both, y explicit, error bar style={line width=0.5pt, solid}, error mark options={rotate=90, mark size=1.5pt, line width=0.5pt}] coordinates {(350,0.640) +- (0,0.006) (700,0.649) +- (0,0.003) (1400,0.651) +- (0,0.002) (2800,0.654) +- (0,0.004)};
\addplot[black!55, line width=1pt, mark=square*, mark size=1.5pt, error bars/.cd, y dir=both, y explicit, error bar style={line width=0.5pt, solid}, error mark options={rotate=90, mark size=1.5pt, line width=0.5pt}] coordinates {(350,0.605) +- (0,0.008) (700,0.611) +- (0,0.009) (1400,0.599) +- (0,0.019) (2800,0.605) +- (0,0.020)};
\addplot[blue!45, line width=1pt, mark=triangle*, mark size=1.9pt, error bars/.cd, y dir=both, y explicit, error bar style={line width=0.5pt, solid}, error mark options={rotate=90, mark size=1.5pt, line width=0.5pt}] coordinates {(350,0.640) +- (0,0.002) (700,0.640) +- (0,0.006) (1400,0.642) +- (0,0.003) (2800,0.644) +- (0,0.003)};
\addplot[black!60, dashed, line width=0.6pt, domain=44:3500, samples=2] {0.544};
\addplot[blue!55!black, line width=0.8pt, densely dashed, mark=o, mark size=1.6pt, mark options={solid}, mark indices={1}, error bars/.cd, y dir=both, y explicit, error bar style={line width=0.5pt, solid}, error mark options={rotate=90, mark size=1.5pt, line width=0.5pt}] coordinates {(56,0.639) +- (0,0.003) (350,0.640)};
\addplot[black!55, line width=0.8pt, densely dashed, mark=square, mark size=1.5pt, mark options={solid}, mark indices={1}, error bars/.cd, y dir=both, y explicit, error bar style={line width=0.5pt, solid}, error mark options={rotate=90, mark size=1.5pt, line width=0.5pt}] coordinates {(56,0.600) +- (0,0.012) (350,0.605)};
\legend{\method{},SeqKD,{Random queries, \method{}'s training},Untrained,{Probes only, \method{}'s training},{Probes only, plain likelihood}}
\end{semilogxaxis}
\begin{semilogxaxis}[curve, at={(budget.south east)}, anchor=south west, xshift=0.9cm, xmin=0.83, xmax=9.7, xtick={1,2,4,8}, xticklabels={1,2,4,8},
  yticklabels={}, xlabel={Probes per domain}]
\addplot[black!60, dashed, line width=0.6pt, domain=0.83:9.7, samples=2] {0.544};
\addplot[blue!55!black, line width=0.8pt, densely dashed, mark=o, mark size=1.6pt, mark options={solid}, error bars/.cd, y dir=both, y explicit, error bar style={line width=0.5pt, solid}, error mark options={rotate=90, mark size=1.5pt, line width=0.5pt}] coordinates {(1,0.608) +- (0,0.006) (2,0.630) +- (0,0.002) (4,0.639) +- (0,0.003) (8,0.648) +- (0,0.006)};
\addplot[black!55, line width=0.8pt, densely dashed, mark=square, mark size=1.5pt, mark options={solid}, error bars/.cd, y dir=both, y explicit, error bar style={line width=0.5pt, solid}, error mark options={rotate=90, mark size=1.5pt, line width=0.5pt}] coordinates {(1,0.526) +- (0,0.004) (2,0.571) +- (0,0.006) (4,0.600) +- (0,0.012) (8,0.630) +- (0,0.004)};
\addplot[blue!55!black, line width=1pt, mark=*, mark size=1.6pt, error bars/.cd, y dir=both, y explicit, error bar style={line width=0.5pt, solid}, error mark options={rotate=90, mark size=1.5pt, line width=0.5pt}] coordinates {(1,0.633) +- (0,0.003) (2,0.640) +- (0,0.004) (4,0.654) +- (0,0.004) (8,0.655) +- (0,0.005)};
\addplot[black!55, line width=1pt, mark=square*, mark size=1.5pt, error bars/.cd, y dir=both, y explicit, error bar style={line width=0.5pt, solid}, error mark options={rotate=90, mark size=1.5pt, line width=0.5pt}] coordinates {(1,0.596) +- (0,0.008) (2,0.599) +- (0,0.007) (4,0.605) +- (0,0.020) (8,0.615) +- (0,0.006)};
\addplot[blue!45, line width=1pt, mark=triangle*, mark size=1.9pt, error bars/.cd, y dir=both, y explicit, error bar style={line width=0.5pt, solid}, error mark options={rotate=90, mark size=1.5pt, line width=0.5pt}] coordinates {(1,0.621) +- (0,0.004) (2,0.636) +- (0,0.010) (4,0.644) +- (0,0.003) (8,0.650) +- (0,0.002)};
\end{semilogxaxis}
\end{tikzpicture}
\caption{Agreement on the test inputs, averaged over the three students, as a function of the budget with four probes per domain (left) and of the number of probes per domain with 2{,}800 responses (right). The light curve with triangles trains on random pool queries, as SeqKD does, but with \method{}'s training. The dashed curves with open markers train on the probe responses alone, without any pool query; the leftmost points of the left panel are these students, with 56 responses. Every point averages three runs per student, training runs for \method{} and draws of the pool queries for the two curves with random queries (six runs for \method{} at the point that the panels share with Table~\ref{tab:main}); the bars show the standard deviation, over the runs, of the three-student mean.}
\label{fig:curves}
\end{figure*}

Figure~\ref{fig:curves} repeats Figure~\ref{fig:budget} and adds three curves; Table~\ref{tab:budget} lists the values of Figure~\ref{fig:budget}.

\begin{table}[t]
\centering
\small
\begin{tabular}{lcccc}
\toprule
Responses & 350 & 700 & 1{,}400 & 2{,}800 \\
\midrule
SeqKD & 0.605 & 0.611 & 0.599 & 0.605 \\
\method{} & 0.640 & 0.649 & 0.651 & 0.654 \\
\midrule
Probes & 1 & 2 & 4 & 8 \\
\midrule
SeqKD & 0.596 & 0.599 & 0.605 & 0.615 \\
\method{} & 0.633 & 0.640 & 0.654 & 0.655 \\
\bottomrule
\end{tabular}
\caption{The values of Figure~\ref{fig:budget} (three-student mean agreement on the test inputs), by number of teacher responses (top) and of probes per domain (bottom).}
\label{tab:budget}
\end{table}

\paragraph{Budget.}
With four probes per domain, we reduce the budget to 1{,}400, 700, and 350 responses. \acq{} buys its queries in one order, so the purchase for a smaller budget is the beginning of the purchase for a larger one; with 700 responses or fewer, both methods train for four epochs instead of two. \method{} is 0.035 to 0.052 above SeqKD at the three smaller budgets. With 350 responses, an eighth of the budget, it already reaches 0.640, within 0.014 of its level with 2{,}800 responses and 0.035 above SeqKD with 2{,}800. \method{}'s curve rises with every increase of the budget, whereas SeqKD's does not: it stays between 0.599 and 0.611, within the variation between its draws. The left ends of the curves explain why SeqKD's curve does not rise. They show the students of Appendix~\ref{app:anchor} that train on the 56 probe responses alone, for 16 epochs: 0.600 with the plain likelihood, the level of SeqKD at every budget, and 0.639 with \method{}'s training, 0.015 below \method{} at the full budget. Random pool queries with \method{}'s training stay between 0.640 and 0.644 at every budget. \acq{}'s queries are level with them with 350 responses, of which only 294 buy pool queries, and add 0.009 with 700, 1{,}400, and 2{,}800 responses (standard errors of 0.002 to 0.004).

\paragraph{Probes.}
With 2{,}800 responses, we give each domain one, two, four, or eight probes; their responses count toward the budget, and the selection is repeated for every number of probes. One probe per domain already brings \method{} within about 0.02 of its level with four, and four probes reach the level of eight (0.654 against 0.655).

\paragraph{When the pool matters.}
The dashed curves of the right panel train on the probes alone. With the plain likelihood, the probes alone gain quickly with their number, from 0.526 with one probe per domain to 0.630 with eight, and random pool queries help only while the probes are very few: SeqKD is 0.070 above the probes alone with one probe and 0.028 above them with two; it is level with them with four and 0.015 below them with eight. \method{}'s training raises the probes-only curve by 0.082 with one probe and by 0.018 with eight. To this curve, \acq{}'s queries add 0.025, 0.009, 0.015, and 0.007 with one, two, four, and eight probes; random pool queries add 0.013, 0.005, 0.005, and 0.002. The pool therefore helps most while in-domain examples are scarce, which is the case that our setting describes.

\section{Why the Baselines Gain Less}
\label{app:baselines}

LoRD, GAD, and GRGC were designed for other regimes. GAD and GRGC were developed on a corpus of about 200{,}000 prompts. In Table~\ref{tab:main}, these two run on the 2{,}800 responses for as many optimizer steps as in their papers, 2{,}400 and 3{,}000. With \gpt{} as the teacher, they reach 0.595 and 0.594 with \llamam{} and 0.607 with \qwenm{}, 0.05 and 0.02 above the untrained students, and stay at 0.500 with \qwens{}, its untrained level. SeqKD gives 0.620, 0.643, and 0.551 with these students, so even with the number of steps of their papers, the two methods stay below plain fine-tuning, and below \method{}, with every student.

In the 64-step runs that tune the learning rate (Appendix~\ref{app:setup}), GAD and GRGC stay within 0.013 of the untrained students. At the authors' learning rate, the student changes little: 78\% to 91\% of its development responses are identical to those of the untrained student. Larger learning rates change the student more, but not toward the teacher. The discriminator that supplies the reward does not separate the student's responses from the teacher's: its mean accuracy over the training is 0.41 to 0.53 at the authors' learning rate and below it, and 0.23 to 0.40 at the two larger rates. At the largest learning rate, agreement falls below the untrained level for every student.

LoRD gains 0.027 with \llamam{} and nothing with the two \qwen{} students (0.004 and $-$0.023). It was designed to revisit 16 to 64 queries over hundreds of stages. With one stage per query, it reaches its gain with \llamam{} at one tenth of its authors' learning rate, and it lowers agreement at every larger rate. With 256 stages, its best learning rate leaves \qwenm{} and \llamam{} within 0.004 of the untrained students and leaves \qwens{} 0.023 below them. These values are averages over the three draws, except that of \llamam{} with 256 stages, which is a single run.

\end{document}